\documentclass[letterpaper]{article} 
\usepackage{aaai2027}  
\usepackage[hyphens]{url}  
\usepackage{graphicx} 
\usepackage{natbib}  
\usepackage{caption} 
\usepackage{algorithm}
\usepackage{algorithmic}

\usepackage{newfloat}
\usepackage{listings}
\DeclareCaptionStyle{ruled}{labelfont=normalfont,labelsep=colon,strut=off} 
\floatstyle{ruled}
\newfloat{listing}{tb}{lst}{}
\floatname{listing}{Listing}

\usepackage{booktabs}

\usepackage{amsmath}
\usepackage{enumitem}
\usepackage{amsmath,amssymb}
\usepackage{amsthm}
\usepackage{multirow} 
\newtheorem{theorem}{Theorem}

\newtheorem*{utheorem}{Theorem}

\usepackage{makecell}
\usepackage{array}

\usepackage{amssymb}
\usepackage{mathtools}

\usepackage{xcolor} 
\usepackage{subfigure}

\title{Not All Labels Need the Same Semantics:\\Label-Aware Semantic Anchoring for Heterogeneous Graph \\ Multi-Label Classification}

\author{
    Chenghao Zhang\textsuperscript{\rm 1,\rm 2}\equalcontrib,
    Qingqing Long\textsuperscript{\rm 1,\rm 2}\equalcontrib,
    Ludi Wang\textsuperscript{\rm 1,\rm 2},
    Wenjuan Cui\textsuperscript{\rm 1,\rm 2},
    Jianjun Yu\textsuperscript{\rm 1,\rm 2}\corresponding,
    Yi Du\textsuperscript{\rm 1,\rm 2,\rm 3}\corresponding
}
\affiliations{
    \textsuperscript{\rm 1}Computer Network Information Center, Chinese Academy of Sciences, Beijing, China\\
    \textsuperscript{\rm 2}University of Chinese Academy of Sciences, Beijing, China\\
    \textsuperscript{\rm 3}Hangzhou Institute for Advanced Study, University of Chinese Academy of Sciences\\
    yujj@cnic.ac.cn, duyi@cnic.cn (corresponding author)
}

\begin{document}

\maketitle

\begin{abstract}
In heterogeneous multi-label node classification, different labels of a node may rely on different relational structures. However, many heterogeneous graph neural networks (HGNNs) construct a shared semantic context for all labels. We term this phenomenon label-support mismatch and show that reusing one normalized selector across labels creates a cross-label probability-mass allocation conflict when their supports overlap weakly. To address this conflict, we propose \textbf{LASA} (\textbf{L}abel-\textbf{A}ware \textbf{S}emantic \textbf{A}nchoring), an asymmetric architecture that pairs complementary structural views. For each node-label pair, its anchoring branch scores a shared pool of meta-path-instantiated semantic channels and aggregates the top-ranked reachable channels into a compact label-specific anchor. Its label-agnostic coverage branch encodes the full heterogeneous graph, preserving contextual information beyond the finite candidate pool.
Our theoretical analysis establishes the shared-selector limitation, the support-preserving property of Top-$k$ compression, and the parameter efficiency of a low-rank label-path prior. Experiments show that LASA outperforms the strongest baselines across all benchmarks.

\end{abstract}

\begin{links}
    \link{Code}{https://aaai.org/example/code}
    \link{Extended version}{https://aaai.org/example/extended-version}
\end{links}

\section{Introduction}
\label{sec:introduction}

Multi-label node classification is an important application of heterogeneous graph neural networks. Heterogeneous multi-label node classification aims to predict multiple labels for target nodes in graphs with typed entities and relations~\cite{bei2025correlation,gupta2025persona}. Evidence for these labels is often distributed across heterogeneous relational structures. For example, the research topics of a paper may be informed by its citation, authorship, or venue connections~\cite{zhang2026cite,zheng2025enhancing}. Heterogeneous graph neural networks(HGNNs) capture such information through relation-aware message passing or meta-path-based aggregation~\cite{mo2025hg,hu2020heterogeneous}. However, a broad class of methods first forms a shared semantic aggregation or node representation and then predicts different labels from this common context~\cite{wang2019heterogeneous,fu2020magnn}. This raises a central question: should every target label of a node rely on the same semantic aggregation?



\begin{figure}[htbp]
  \centering
  \includegraphics[width=0.95\linewidth]{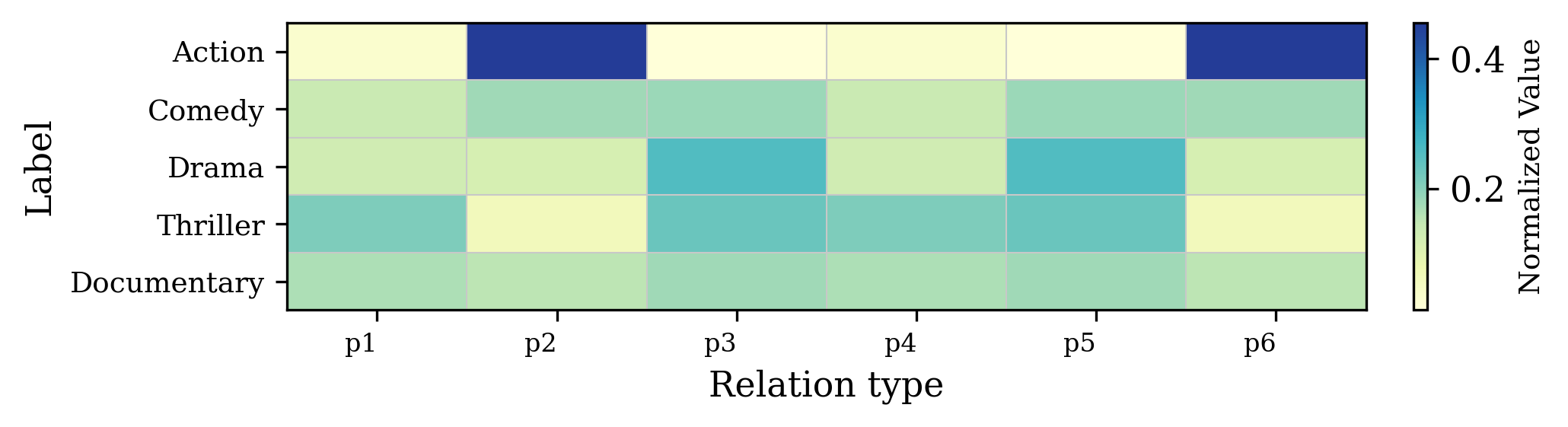}
  \caption{Label-meta-path correlations on IMDB. Each cell reports $R_{c,p}=\max(0,\operatorname{corr}(Y_c,X_p))$, where $Y_c$ is the binary indicator of label $c$ and $X_p(v)=\log(1+|\mathcal{N}_p(v)|)$ measures the reachability strength of meta-path $p$ from node $v$.}
  \label{fig:label_path_correlation}
\end{figure}

Different labels may exhibit distinct associations with heterogeneous semantic channels, which are generally represented by meta-paths. We compute the positive correlation between each label indicator and the reachability strength of each candidate meta-path in IMDB~\cite{lv2021we}. As shown in Figure~\ref{fig:label_path_correlation}, Action is strongly associated with $p_2$ and $p_6$, whereas Drama exhibits higher correlations with $p_3$ and $p_5$. These distinct label-meta-path association profiles motivate \textit{\textbf{label-support mismatch}}, where different labels may rely on different or weakly overlapping subsets of semantic channels.

The core bottleneck arises when label-support mismatch is combined with a single normalized semantic selector shared across target labels. Such a selector distributes a unit probability budget over all candidate channels. When label supports overlap insufficiently, increasing the mass assigned to channels important for one label inevitably reduces the mass available to another. The shared selector must therefore compromise among competing semantic requirements instead of adapting independently to each target. Theorem~\ref{thm:mismatch} formalizes this cross-label mass-allocation conflict by bounding the support mass that a shared normalized selector can simultaneously assign to weakly overlapping label supports.




Addressing this mismatch entails three challenges. \textbf{(1) Label-conditioned semantic allocation.} Each target label requires a separate allocation over semantic channels, whereas existing heterogeneous GNNs generally aggregate relations or meta-paths into a representation shared by all output labels~\cite{fu2020magnn,wang2019heterogeneous}. \textbf{(2) Node-sensitive adaptation.} Even for the same label, channel reachability and local evidence vary across nodes; multi-label graph methods mainly model node-label compatibility or label dependencies, rather than node-label-conditioned allocation over heterogeneous channels~\cite{bei2025correlation,sunmulti,zhou2021multi,gao2019semi}. \textbf{(3) Global semantic coverage.} Explicit meta-path selection or search is confined to a finite candidate semantic space~\cite{li2024long,ding2021diffmg,yun2019graph}; evidence outside this set cannot be selected and thus requires complementary full-graph coverage.



To address these challenges, we propose LASA (\textbf{L}abel-\textbf{A}ware \textbf{S}emantic \textbf{A}nchoring), an asymmetric anchoring-coverage architecture. LASA explicitly allocates heterogeneous semantic channels for each node-label pair. Its anchoring branch first learns label-specific preferences over meta-path-instantiated channels, adapts them to node-local evidence, and retains the Top-$k$ channels as a compact anchor for each node-label pair. The coverage branch encodes the full graph to preserve context beyond $\mathcal{P}$, and label-conditioned gates fuse the two views for prediction. An optional low-rank approximation reduces the storage of the label-path prior.

Our contributions are summarized as follows:
\begin{itemize}[leftmargin=*,nosep]
     \item To the best of our knowledge, we are the first to formalize label-support mismatch in heterogeneous multi-label node classification. Through theoretical analysis, we derive an upper bound on the support mass that a shared normalized selector can simultaneously assign to weakly overlapping label supports.
    \item We theoretically analyze compact and parameter-efficient semantic anchoring, establishing conditions for Top-$k$ support compression and characterizing the approximation-storage trade-off of a low-rank label-path prior.         
    \item We propose LASA, an asymmetric anchoring-coverage architecture that explicitly allocates Top-k reachable heterogeneous semantic channels for each node-label pair, while retaining complementary structural context through a label-independent full-graph coverage branch.
    \item We evaluate LASA on three heterogeneous multi-label node-classification benchmarks. The results show consistent improvements over the latest baselines.
\end{itemize}

\section{Related Work}
\label{sec1:related}

\textbf{(1) Meta-path-based HGNNs.}
Meta-path-based HGNNs encode high-order typed relations through predefined or learned semantic structures. HAN~\cite{wang2019heterogeneous} aggregates meta-path-specific neighborhoods and combines them through semantic attention, while MAGNN~\cite{fu2020magnn} additionally models intermediate nodes along each path. GTN~\cite{yun2019graph} and DiffMG~\cite{ding2021diffmg} reduce manual design through learned edge-type compositions or differentiable meta-graph search. LMSPS~\cite{li2024long} further samples and evaluates long-range meta-paths, making structure search practical on large heterogeneous graphs. These methods discover or weight structures for a task or node representation, but do not explicitly allocate a separate normalized channel distribution to each node-label pair.
\textbf{(2) Meta-path-free relation-aware HGNNs.}
Relation-aware models propagate information directly over typed edges. RGAT~\cite{busbridge2019relational} uses relation-dependent attention, HGT~\cite{hu2020heterogeneous} parameterizes attention by node and edge types, and SimpleHGN~\cite{lv2021we} incorporates edge-type embeddings into graph attention. PHGT~\cite{lu2024heterogeneous} develops a heterogeneous graph Transformer based on poly-tokenization. These models' structural aggregation is generally shared across target labels rather than conditioned on each label.
\textbf{(3) Multi-label graph methods.}
Multi-label graph learning mainly models node-label compatibility and dependencies among labels~\cite{gao2019semi,zhou2021multi,xiao2022semantic}. CorGCN~\cite{bei2025correlation} constructs label-correlated graph views, while LIP~\cite{sunmulti} propagates label influences through graph representations. Studies on heterogeneous networks further consider activity graphs, type-specific label spaces, or specialized application settings~\cite{zhou2014activity,dos2016multilabel}. TriPer~\cite{gupta2025persona}, for example, addresses scarce-label persona identification on dynamic user-product graphs through in-context graph learning. These methods adapt graph learning to multi-label targets, but do not explicitly select typed semantic channels for each node-label pair.
Unlike these approaches, LASA explicitly allocates reachable, schema-grounded semantic channels for each node-label pair, complemented by a label-independent full-graph representation.
Broader comparisons are provided in the Appendix~\ref{sec:related}.


\section{Cross-Label Semantic-Support Conflict}
\label{sec:theory}

\subsection{Label-Dependent Semantic Support}
\label{sec:label_dependent_support}

\paragraph{Heterogeneous multi-label node classification.}
Let $\mathcal{G}=(\mathcal{V},\mathcal{E},\mathcal{T},\mathcal{R})$ be a heterogeneous graph. Each node $v\in\mathcal{V}$ has a type $\tau(v)\in\mathcal{T}$, and each edge $e$ has a relation type in $\mathcal{R}$. Let $\mathcal{V}_{T}\subseteq\mathcal{V}$ denote the target nodes and let $\mathcal{C}=\{1,\ldots,C\}$ be the label set. Each target node $v\in\mathcal{V}_{T}$ is associated with a multi-label target vector
\(
    \mathbf{y}_{v}\in\{0,1\}^{C}.
\)
Multiple entries of $\mathbf{y}_{v}$ may simultaneously be positive. 
The task is to learn a predictor that produces $\widehat{\mathbf{y}}_v\in[0,1]^C$ for each target node. In a heterogeneous graph, however, different labels of the same node may draw evidence from different typed relational structures. 
\paragraph{Label-dependent semantic support and shared selection.}
We consider a finite set of candidate semantic channels
\(
    \mathcal{P}=\{p_1,\ldots,p_P\}.
\)
which are generally represented by candidate meta-paths.
For each label $c\in\mathcal{C}$ and channel $p\in\mathcal{P}$, let
\(
    \rho^\star(c,p)
\)
denote the latent relevance of channel $p$ to label $c$. Given a support size $M$, define the dominant semantic support of label $c$ as
\begin{equation}
    \Omega_c
    =
    \operatorname{TopM}_{p\in\mathcal{P}}
    \rho^\star(c,p),
\end{equation}
where $\Omega_c\subseteq\mathcal{P}$ contains the $M$ channels with the largest latent label-level relevance.

Consider a normalized semantic selector $\alpha(\cdot)$ shared across labels. For a fixed node $v$, the selector produces one distribution $\alpha(\cdot)$ that is shared across all target labels of that node:
$
    \alpha(p)\geq 0,
    \sum_{p\in\mathcal{P}}\alpha(p)=1.
$
For any subset $A\subseteq\mathcal{P}$, let
$
\alpha(A)=\sum_{p\in A}\alpha(p)
$
denote the selector mass assigned to $A$. In particular, $\alpha(\Omega_c)$ is the mass assigned to the dominant semantic support of label $c$. Since the same normalized distribution $\alpha$ is shared by all target labels of the fixed node, different label supports must draw probability mass from the same unit budget. 
This raises the central question: when $\Omega_{c_1}$ and $\Omega_{c_2}$ \textbf{overlap weakly}, can $\alpha$ simultaneously assign sufficiently large probability mass to \textbf{both of them}?

\subsection{Cross-Label Semantic-Support Conflict}
\label{sec:cross_label_conflict}

\paragraph{A two-label example.}
Consider four candidate semantic channels,
\(
    \mathcal{P}=\{p_1,p_2,p_3,p_4\},
\)
and two labels whose dominant supports are
$
    \Omega_{c_1}=\{p_1,p_2\},
    \Omega_{c_2}=\{p_3,p_4\}.
$
Suppose that the shared selector is required to assign at least $1-\eta$ mass to the support of each label, i.e.,
$
    \alpha(\Omega_{c_1})\geq 1-\eta,
    \alpha(\Omega_{c_2})\geq 1-\eta.
$
For $\Omega_{c_1}\cap\Omega_{c_2}=\varnothing$, we have
$
    \alpha(\Omega_{c_1})
    +
    \alpha(\Omega_{c_2})
    =
    \alpha(\Omega_{c_1}\cup\Omega_{c_2})
    \leq 1.
$
and hence $\eta\geq 1/2.$
Thus, a single normalized allocation cannot place more than $1/2$ of its total mass on each of two disjoint label supports simultaneously.  As a result, one label-shared normalized allocation cannot independently concentrate on two disjoint supports because both labels draw from the same unit probability budget.

\paragraph{Conflict under label-support mismatch.}
Disjoint supports represent an extreme case. More generally, the dominant semantic supports of two labels may overlap partially. We say that labels $c_1$ and $c_2$ exhibit \textbf{label-support mismatch} when $\Omega_{c_1}$ and $\Omega_{c_2}$ are only partially overlapping or share insufficient support for their respective semantic requirements. 

\begin{theorem}[Completeness limit of a shared semantic selector]
\label{thm:mismatch}
Let $\alpha(\cdot)$ be a normalized semantic distribution shared across the target labels of node $v$. For two labels $c_1,c_2\in\mathcal{C}$ and $\delta\in(0,1]$, define their reusable overlap mass
\begin{equation}
    m_{\alpha}(c_1,c_2)
    =
    \alpha(\Omega_{c_1}\cap\Omega_{c_2})
    =
    1-\delta.
\end{equation}
Define the support mass simultaneously attained by the two labels as
\begin{equation}
    \gamma_{\alpha}(c_1,c_2)
    =
    \min\left\{
        \alpha(\Omega_{c_1}),
        \alpha(\Omega_{c_2})
    \right\}.
    \label{eq:joint_support_mass}
\end{equation}
Then
\begin{equation}
    \gamma_{\alpha}(c_1,c_2) \leq 1- \frac{\delta}{2}<1.
    \label{eq:joint_mass_upper_bound}
\end{equation}
\end{theorem}
The proof is provided in Appendix A.1. As the reusable overlap mass decreases, $\delta$ increases and the bound in Eq. (4) tightens. Figure 1 illustrates this motivation through distinct label-path associations on IMDB. In the extreme case of disjoint supports ($\delta=1$), at least one label receives no more than half of the total selector mass.


This result motivates the first design requirement, \textbf{(1) label-conditioned semantic allocation}: a shared selector $\alpha(\cdot)$ should be replaced with a label-conditioned selector $\alpha_c(\cdot)$. Beyond label conditioning, two additional requirements arise from the node-local nature of structural evidence and the finite candidate space.
\textbf{(2) Node-sensitive semantic allocation:} Label conditioning alone would assign the same channel preference to all nodes evaluated for label $c$. However, channel reachability, reachable
endpoints, and neighborhood content vary across nodes. The allocation should therefore depend on both the node and label, yielding $\alpha_\theta(v,c,p)$.
\textbf{(3) Global semantic coverage:} Explicit selection can access only channels in $\mathcal{P}$ and cannot select evidence outside this action space. The node-label-specific anchor should therefore be complemented by a full-graph representation that is not restricted to $\mathcal{P}$.
\section{Model: LASA}
\label{sec:method}

Section~\ref{sec:theory} identifies three requirements for semantic modeling: target-conditioned allocation, node-sensitive adaptation, and complementary coverage beyond a finite candidate space. LASA addresses them with an asymmetric anchoring-coverage architecture.

\subsection{Model Overview and Candidate Semantic Space}
\label{sec:overview}

\begin{figure*}[t]
    \centering
    \includegraphics[width=0.95\linewidth]{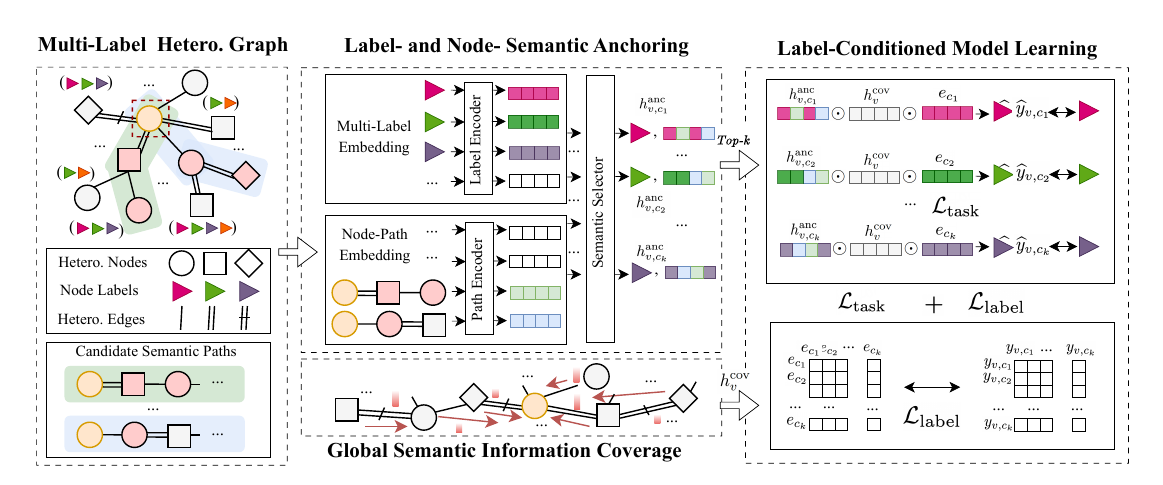}
    \caption{Overview of LASA. For each node-label pair $(v,c)$, the anchoring branch encodes candidate semantic channels and performs node-label-conditioned Top-$k$ selection to construct a compact anchor $h_{v,c}^{\mathrm{anc}}$. In parallel, the coverage branch encodes the full heterogeneous graph into a label-independent context $h_v^{\mathrm{cov}}$, retaining information beyond the finite candidate space. Label-conditioned gates fuse the two views into $h_{v,c}^{\mathrm{final}}$, which is matched with the label embedding $e_c$ for prediction. Label embeddings are regularized by training-set label co-occurrence.}
    \label{fig:architecture}
\end{figure*}

\paragraph{Model overview.}
Given node features $\{h_u^{(0)},h_v^{(0)}\}_{u,v\in\mathcal{V}}$, LASA adopts an asymmetric two-branch architecture. 
For each node-label pair $(v,c)$, the anchoring branch selects candidate semantic channels to form a label-specific anchor $h_{v,c}^{\mathrm{anc}}$, while the coverage branch encodes the full heterogeneous graph into a label-agnostic context $h_v^{\mathrm{cov}}$. Label-conditioned gates fuse the two views for prediction, as illustrated in Figure~\ref{fig:architecture}.


\paragraph{Candidate semantic space.}
The anchoring branch operates over a finite meta-path pool $\mathcal{P}=\{p_1,\ldots,p_P\}$. LASA automatically enumerate schema-valid meta-paths up to length $L_{\max}$, screen them by training-split coverage, and rank them by empirical label-path relevance. The global and label-specific shortlists are merged and deduplicated, followed by budgeted maximum marginal relevance (MMR) selection:
\begin{equation}
\begin{aligned}
    \mathcal{P}
    =
    \operatorname{MMR}_{B_{\max}}
    \left(
        \mathcal{P}_{\mathrm{global}}
        \cup
        \bigcup_{c\in\mathcal{C}}\mathcal{P}_c
    \right),
    |\mathcal{P}|\leq B_{\max}.
\end{aligned}
\label{eq:candidate_pool}
\end{equation}
where $\mathcal{P}_{\mathrm{global}}$ and $\mathcal{P}_c$ denote the global and label-specific shortlists, respectively. MMR denotes the maximum marginal relevance.
The detailed candidate-ranking and redundancy-control procedures are provided in Appendix~\ref{app:method}.
The resulting $\mathcal{P}$ is one candidate pool shared by all labels.

\textbf{Candidate semantic space.}
The anchoring branch operates over a finite meta-path
pool $\mathcal{P}=\{p_1,\ldots,p_P\}$.
We automatically enumerate schema-valid meta-paths
up to length $L_{\max}$, screen them by training-split
coverage, and rank them by empirical label-path relevance.
The global and label-specific shortlists are merged and
deduplicated, followed by budgeted maximum marginal
relevance (MMR) selection:
\begin{equation}
\begin{aligned}
    \mathcal{P}
    =
    \operatorname{MMR}_{B_{\max}}
    \left(
        \mathcal{P}_{\mathrm{global}}
        \cup
        \bigcup_{c\in\mathcal{C}}\mathcal{P}_c
    \right),
    |\mathcal{P}|\leq B_{\max}.
\end{aligned}
\label{eq:candidate_pool}
\end{equation}
where $\mathcal{P}_{\mathrm{global}}$ and $\mathcal{P}_c$
denote shortlists ranked by maximum relevance across
labels and relevance to label $c$, respectively.
MMR balances relevance, redundancy, and structural cost.
The resulting pool is shared across all labels.
See Appendix B.1 for details.

\subsection{Label- and Node-Adaptive Semantic Anchoring}
\label{sec:anchoring}

\paragraph{Label-conditioned semantic preference.}
To satisfy label-conditioned semantic allocation, each label $c\in\mathcal{C}$ is associated with an embedding $e_c\in\mathbb{R}^{d}$ and a selector query
\begin{equation}
    q_c^{\mathrm{sel}}
    =
    W_Q^{\mathrm{sel}}e_c
    \in\mathbb{R}^{d}.
    \label{eq:selector_query}
\end{equation}
LASA optionally introduces a label-path prior $B\in\mathbb{R}^{C\times P}$ for large label spaces, where $B_{c,p}$ represents a learnable population-level preference of label $c$ for channel $p$. When the prior is disabled, $B_{c,p}=0$. The detailed formulation is provided in Appendix~\ref{app:method}.
The query $q_c^{\mathrm{sel}}$ provides a dynamic label-conditioned matching direction, while $B_{c,p}$ supplies a population-level label-channel preference.

\paragraph{Node-sensitive local channel evidence.}
Label conditioning alone would still permit the same label-specific preference to be reused for all nodes. LASA therefore instantiates each candidate channel using the local structure of the current target node. For $p\in\mathcal{P}$, let $\mathcal{N}_p(v)$ be the deduplicated set of endpoints reachable from $v$ along meta-path $p$. Multiple path instances terminating at the same endpoint do not introduce additional weight. The corresponding channel representation is
\begin{equation}
\begin{aligned}
    h^{(l)}_{p,c}(v)
    &=
    \operatorname{LN}\!\left(
        \sigma\!\left(
            \sum_{u\in\mathcal{N}_p(v)}
            \gamma_{v,u}^{p,c,(l)}
            W^{\mathrm{ch}}h_{u,c}^{(l-1)}
        \right)
    \right),    
\end{aligned}
\label{eq:channel_repr}
\end{equation}
where 
\(
\gamma_{v,u}^{p,c,(l)}=
    \operatorname{softmax}_{u\in\mathcal{N}_p(v)}
    a\!\left(h_{v,c}^{(l-1)},h_{u,c}^{(l-1)},r_p\right),
\)
$r_p\in\mathbb{R}^{d}$ is a learned path signature.
Channel specificity arises from learned path signature $r_p$ and the node-dependent endpoint set $\mathcal{N}_p(v)$.
Consequently, the same path can encode different evidence at different nodes.
The resulting node-channel key is
\begin{equation}
    k_{v,c,p}^{\mathrm{sel},{(l)}}
    =
    W_K^{\mathrm{sel}}
    \left[
        h_{v,c}^{(l-1)}
        \,\Vert\,
        h^{(l)}_{p,c}(v)
        \,\Vert\,
        r_p
    \right]
    \in\mathbb{R}^{d}.
    \label{eq:selector_key}
\end{equation}
Let
\(
    \mathcal{P}_v
    =
    \{p\in\mathcal{P}:\mathcal{N}_p(v)\neq\varnothing\}
\)
denote the channels reachable from $v$. If $\mathcal{N}_p(v)=\varnothing$, we set $h^{(l)}_p(v)=\mathbf{0}$ and define the reachability mask: $m_{v,p}=0$ if $p\in\mathcal P_v$, and $m_{v,p}=-\infty$ otherwise.

\paragraph{Unified semantic allocation and sparse anchor.}
LASA combines label-conditioned preference and node-sensitive evidence through
\begin{equation}
    s^{(l)}_\theta(v,c,p)
    =
    \frac{
        (q_c^{\mathrm{sel}})^\top
        k_{v,c,p}^{\mathrm{sel},(l)}
    }{\sqrt{d}}
    +
    B_{c,p}
    +
    m_{v,p}.
    \label{eq:selector_score}
\end{equation}
The first term is a dynamic node-label-channel compatibility computed from the label query and node-channel key. Other terms are defined above. We place $s^{(l)}_\theta(v,c,p)$ a temperature-scaled softmax over $\mathcal{P}$ and have a dense pre-selection distribution $\widetilde{\alpha}^{(l)}_\theta(v,c,\cdot)$. LASA then retains the highest-scoring reachable channels and renormalizes their mass to obtain the node-label-specific sparse allocation $\alpha^{(l)}_\theta(v,c,\cdot)$, whose exact definition is given in next paragraph. 
The semantic anchor representation is
\begin{equation}
    h_{v,c}^{\mathrm{anc},(l)}
    =
    \sum_{p\in\mathcal{P}}
    \alpha^{(l)}_\theta(v,c,p)h^{(l)}_{p,c}(v).
    \label{eq:anchor_out}
\end{equation}
This is a label-node aware semantic anchoring.
For a fixed node, changing $c$ changes both $q_c^{\mathrm{sel}}$ and $B_{c,p}$ and can therefore change the normalized allocation. For a fixed label, changing $v$ changes the reachable channels, their local representations, and the node-channel keys, and can likewise change the allocation.
\paragraph{Compact Top-$k$ semantic anchoring.}
Given the scores in Eq.~\eqref{eq:selector_score}, LASA first forms the dense pre-selection distribution
\(
\widetilde{\alpha}^{(l)}_\theta(v,c,p)
=
\operatorname{softmax}_{p\in\mathcal P_v}
\left(s^{(l)}_\theta(v,c,p)/\tau\right),
\)
where $\tau>0$ is the temperature. It then retains
\(
\mathcal K^{(l)}_{v,c}
=
\operatorname{TopK}_{p\in\mathcal P_v}s^{(l)}_\theta(v,c,p)
\)
and renormalizes:
\begin{equation}
    \alpha^{(l)}_\theta(v,c,p)
    =
    \begin{cases}
        \displaystyle
        \frac{
            \widetilde{\alpha}^{(l)}_\theta(v,c,p)
        }{
            \sum_{q\in\mathcal{K}^{(l)}_{v,c}}
            \widetilde{\alpha}^{(l)}_\theta(v,c,q)
        },
        & p\in\mathcal{K}^{(l)}_{v,c},\\[3mm]
        0, & \text{otherwise}.
    \end{cases}
    \label{eq:sparse_selector}
\end{equation}
This sparsification prevents the long tail of lower-scoring channels from entering the anchor and reduces its active support from $P_v$ to $k$.
Let
\(
S_k^\star(v,c)
=
\operatorname{TopK}_{p\in\mathcal P_v}\rho^\star(v,c,p)
\)
denote the dominant set under the latent local relevance
$\rho^\star(v,c,p)$.

\begin{theorem}[Conditional fidelity of Top-$k$ support compression]
\label{thm:concentration}
If
\(
|s_\theta(v,c,p)-\rho^\star(v,c,p)|\leq\varepsilon,
\)
$\forall p\in\mathcal P_v$, and the relevance margin satisfies
$\Delta_k>2\varepsilon$, then
\(
\mathcal K_{v,c}=S_k^\star(v,c)
\)
and
\begin{equation}
\resizebox{0.88\linewidth}{!}{$
\displaystyle
\sum_{p\in S_k^\star(v,c)}
\widetilde{\alpha}_\theta(v,c,p)
\geq
\left[
1+
\frac{P_v-k}{k}
\exp\left(
-\frac{\Delta_k-2\varepsilon}{\tau}
\right)
\right]^{-1}
$}
\label{eq:dense_concentration_bound}
\end{equation}
\end{theorem}
Theorem~\ref{thm:concentration} shows that Top-$k$ preserves dominant channels when score errors cannot reverse their ordering at the selection boundary. As the effective relevance gap $\Delta_k-2\varepsilon$ increases relative to $\tau$, more dense selector mass is guaranteed to be retained, motivating compact semantic anchoring. The proof is provided in Appendix~\ref{app:theory}.

\subsection{Complementary Global Semantic Coverage}
\label{sec:coverage}

The anchoring branch can explicitly select only from the finite action space $\mathcal{P}$. To provide complementary contextual grounding, the coverage branch operates directly on the original full heterogeneous graph:
\begin{equation}
    h_v^{\mathrm{cov},(l)}
    =
    \operatorname{Enc}_{\mathrm{cov}}
    \left(
        \mathcal{G},
        \{h_u^{cov,(l-1)}\}_{u\in\mathcal{V}}
    \right)_v
    \in\mathbb{R}^{d},
    \label{eq:coverage_repr}
\end{equation}
where $\operatorname{Enc}_{\mathrm{cov}}$ performs relation-aware aggregation over the full heterogeneous adjacency and produces a label-independent representation. It is not restricted to the candidate meta-paths in $\mathcal{P}$. The resulting asymmetry is intentional: the anchoring branch performs explicit label-aware selection within a finite and controlled semantic space, while the coverage branch preserves broader information from the full graph. Apart from the shared type-specific inputs $h_v^{(0)}$, the coverage encoder and the anchor encoder have independent parameters. This branch can mitigate potential incompleteness of the candidate pool.

\subsection{Label-Conditioned Model Learning}
\label{sec:integration}

LASA combines the coverage and anchoring branches using two independent gates:
\begin{equation}
\begin{aligned}
    h_{v,c}^{\mathrm{final}}
    &=
    g_1(v,c)\odot h_v^{\mathrm{cov},(L)}
    +
    g_2(v,c)\odot h_{v,c}^{\mathrm{anc},(L)}.
\end{aligned}
\label{eq:fusion}
\end{equation}
where 
\(    g_i(v,c)=
    \sigma\!\left(
        \operatorname{MLP}_i
        \left[
            h_v^{\mathrm{cov},L}
            \,\Vert\,
            h_{v,c}^{\mathrm{anc},L}
        \right]
    \right),
    i\in\{1,2\}.\)
Both gates are computed separately for every $(v,c)$ pair. They use independent sigmoid-activated MLPs and are not constrained to sum to one. The fusion module therefore adjusts the contribution of broad graph context and the semantic anchor for the current node-label pair.

The same label embeddings used by the selector are also used for prediction. LASA projects the fused node-label representation and label embedding into a common matching space, let 
\(
z_{v,c}^{\mathrm{node}}=W_hh_{v,c}^{\mathrm{final}}+b_h,
\)
\(
    z_c^{\mathrm{label}}=W_ee_c+b_e,
\)we have
\begin{equation}
\begin{aligned}
    \ell_{v,c}
    &=
    \frac{
        (z_{v,c}^{\mathrm{node}})^\top
        z_c^{\mathrm{label}}
    }{\sqrt{d}}
    +
    b_c^{\mathrm{pred}},
    \widehat{y}_{v,c}
    =
    \sigma_c(\ell_{v,c}).
\end{aligned}
\label{eq:prediction}
\end{equation}

All learnable components, including the selector, label embeddings, label-path prior, coverage encoder, fusion module, and prediction head, are optimized jointly:
\begin{equation}
    \mathcal{L}
    =
    \mathcal{L}_{\mathrm{task}}
    +
    \lambda_{\mathrm{label}}
    \mathcal{L}_{\mathrm{label}},
    \label{eq:total_loss}
\end{equation}
where 
\(
\mathcal{L}_{\mathrm{task}}
=
\operatorname{BCE}(y_{v,c},\widehat{y}_{v,c}),
\mathcal{L}_{\mathrm{label}}
=
\frac{1}{C^2}\|S-G\|_F^2,
\)
, $y_{v,c}$ denotes the ground-truth and  $S_{c,c'}=\operatorname{cos}(e_c,e_{c'})$ and $G$ is the label co-occurrence matrix constructed from the training set. See detailed construction in Appendix~\ref{app:method}. 

\subsection{Efficient Low-Rank Approximation}
\label{sec:sparse_lowrank}
The full label-path prior $B\in\mathbb{R}^{C\times P}$ requires $CP$ parameters. To reduce its storage cost, we optionally parameterize it as $B=\Phi\Psi^\top$,
where
\(
    \Phi\in\mathbb{R}^{C\times K}
\),
\(
    \Psi\in\mathbb{R}^{P\times K}
\). This parameterization constrains $\operatorname{rank}(B)\leq K$ and reduces the parameter storage from $CP$ to $K(C+P)$. Let $R\in\mathbb{R}^{C\times P}$ denote the corresponding theoretical label-channel relevance matrix, with singular values $\sigma_1\geq\sigma_2\geq\cdots\geq0$.

\begin{theorem}[Low-rank approximation and parameter storage]
\label{thm:lowrank}
Let $R_K$ be the best rank-$K$ approximation of $R$ in Frobenius norm. Then
\(
    \left\|R-R_K\right\|_F
    =
    \left(
        \sum_{i>K}\sigma_i^2
    \right)^{1/2}.
    \label{eq:lowrank_error}
\)
\end{theorem}
Consequently, when the tail energy $\sum_{i>K}\sigma_i^2$ is small, the relevance matrix $R$  is well approximated by a rank-$K$ matrix under the Frobenius norm.
The proof is provided in Appendix~\ref{app:theory}.

\section{Experiments}\label{sec:experiments}
\subsection{Experimental Setup}\label{sec:setup}

\paragraph{Datasets and Evaluation Metrics.}
We evaluate LASA on three heterogeneous multi-label graph benchmarks: IMDB~\cite{lv2021we} , Amazon~\cite{gupta2025persona} ,and CITE~\cite{zhang2026cite}. 
Table~\ref{tab:dataset_info} summarizes their statistics.
All datasets contain multiple node types and edge types, with target nodes assigned to multiple labels. We report Micro-F1, Macro-F1, and Sample-F1.
\begin{table}[t]
\centering
\resizebox{\linewidth}{!}{
\begin{tabular}{lccccc}
\toprule
\textbf{Dataset} & \textbf{Domain} & \textbf{Node Types} & \textbf{\# Nodes} & \textbf{\# Edges} & \textbf{\# Labels} \\
\midrule
IMDB & Movie & 4 & 21,420 & 40,341 & 5 \\
Amazon & E-commerce & 3 & 13,973 & 17,251 & 6 \\
CITE & Chemistry & 4 & 436,381 & 1,995,609 & 60 \\
\bottomrule
\end{tabular}
}
\caption{Statistical information of the heterogeneous multi-label datasets.}
\label{tab:dataset_info}
\end{table}

\paragraph{Baselines and Evaluation Protocol.}
\begin{table*}[htbp]
\centering
\setlength{\tabcolsep}{4pt}
\renewcommand{\arraystretch}{1.1}
\small
\resizebox{\linewidth}{!}{
\begin{tabular}{l ccc ccc ccc}
\toprule
\multirow{2}{*}{\textbf{Method}} &
\multicolumn{3}{c}{\textbf{IMDB}} &
\multicolumn{3}{c}{\textbf{Amazon}} &
\multicolumn{3}{c}{\textbf{CITE}} \\
\cmidrule(lr){2-4}\cmidrule(lr){5-7}\cmidrule(lr){8-10}
& \textbf{Micro-F1} & \textbf{Macro-F1} & \textbf{Sample-F1}
& \textbf{Micro-F1} & \textbf{Macro-F1} & \textbf{Sample-F1}
& \textbf{Micro-F1} & \textbf{Macro-F1} & \textbf{Sample-F1} \\
\midrule

\multicolumn{10}{l}{\textit{Meta-path based methods}} \\
HAN & $0.5708 _{\pm0.0075}$ & $0.5047 _{\pm0.0068}$ & $0.5327 _{\pm0.0071}$ & $0.6290 _{\pm0.0081}$ & $0.1904 _{\pm0.0120}$ & $0.6256 _{\pm0.0085}$ & $0.3729 _{\pm0.0053}$ & $0.0063 _{\pm0.0004}$ & $0.3712 _{\pm0.0099}$ \\
MAGNN & $0.6046 _{\pm0.0045}$ & $0.5601 _{\pm0.0038}$ & $0.5776 _{\pm0.0042}$ & $\underline{0.9010} _{\pm0.0031}$ & $0.5190 _{\pm0.0069}$ & $\underline{0.8541} _{\pm0.0040}$ & $\underline{0.3851}_{\pm0.0051}$ & $0.0064 _{\pm0.0003}$ & $\underline{0.3820} _{\pm0.0095}$ \\
GTN & $0.5438_{\pm0.0023}$ & $0.4680_{\pm0.0087}$ &$ 0.5225_{\pm0.0064}$ & $0.5961_{\pm0.0105}$ & $0.1284_{\pm0.0112}$ & $0.6010_{\pm0.0146}$ & OOM & OOM & OOM \\
LMSPS & $0.6429_{\pm0.0245}$ & $0.6270_{\pm0.0192}$ & $\underline{0.6402}_{\pm0.0237}$ & $0.8453_{\pm0.0136}$ & $0.6549_{\pm0.0257}$ & $0.7687_{\pm0.0170}$ & $0.3306_{\pm0.0013}$ & $\underline{0.0128}_{\pm0.0021}$ & $0.3289_{\pm0.0031}$ \\
\addlinespace[2pt]

\multicolumn{10}{l}{\textit{Relation-aware methods}} \\
RGAT & $0.6286_{\pm0.0041}$ & $0.5831 _{\pm0.0035}$ & $0.6113 _{\pm0.0039}$ & $0.7616 _{\pm0.0058}$ & $0.5015 _{\pm0.0072}$ & $0.7518 _{\pm0.0061}$ & $0.2925 _{\pm0.0044}$ & $0.0055 _{\pm0.0002}$ & $0.2490 _{\pm0.0089}$ \\
HGT & $0.6277 _{\pm0.0033}$ & $0.6002_{\pm0.0029}$ & $0.6196 _{\pm0.0031}$ & $0.7480 _{\pm0.0048}$ & $0.6285 _{\pm0.0051}$ & $0.7797 _{\pm0.0045}$ & $0.2567 _{\pm0.0039}$ & $0.0068_{\pm0.0011}$ & $0.2484 _{\pm0.0078}$ \\
SimpleHGN& $0.6274_{\pm0.0052}$ & $0.5898 _{\pm0.0047}$ & $0.6093 _{\pm0.0050}$ & $0.8606 _{\pm0.0043}$ & $0.6564_{\pm0.0055}$ & $0.8502 _{\pm0.0045}$ & $0.3623 _{\pm0.0048}$ & $0.0062 _{\pm0.0003}$ & $0.3463 _{\pm0.0101}$ \\
PHGT & $0.6385_{\pm0.0044}$ & $0.6059_{\pm0.0067}$ & $0.6282_{\pm0.0035}$ & $0.8942_{\pm0.0094}$ & $\underline{0.7971}_{\pm0.0215}$ & $0.8364_{\pm0.0105}$ & OOM & OOM & OOM \\
\addlinespace[2pt]

\multicolumn{10}{l}{\textit{Multi-label graph methods}} \\
CorGCN & $0.5752 _{\pm0.0082}$ & $0.1228 _{\pm0.0115}$ & $0.5171 _{\pm0.0091}$ & $0.5991 _{\pm0.0103}$ & $0.5487 _{\pm0.0098}$ & $0.5774 _{\pm0.0108}$ & $0.3736_{\pm0.0055}$ & $0.0063 _{\pm0.0004}$ & $0.3706 _{\pm0.0093}$ \\
TriPer & $\underline{0.6628}_{\pm0.0451}$ & $\underline{0.6462} _{\pm0.0512}$ & $0.5310 _{\pm0.0398}$ & $0.5660 _{\pm0.0423}$ & $0.3075 _{\pm0.0288}$ & $0.5162 _{\pm0.0415}$ & $0.1124 _{\pm0.0156}$ & $0.0070 _{\pm0.0015}$ & $0.0538 _{\pm0.0112}$ \\
\addlinespace[2pt]
\midrule
\textbf{LASA} & $\textbf{0.6669} _{\pm0.0013}$ & $\textbf{0.6514} _{\pm0.0021}$ & $\textbf{0.6591} _{\pm0.0025}$ & $\textbf{0.9282} _{\pm0.0015}$ & $\textbf{0.8014} _{\pm0.0025}$ & $\textbf{0.9138} _{\pm0.0017}$ & $\textbf{0.4512} _{\pm0.0032}$ & $\textbf{0.0167} _{\pm0.0009}$ & $\textbf{0.4401} _{\pm0.0056}$ \\ 
\bottomrule
\end{tabular}
}
\caption{Overall performance on heterogeneous multi-label node classification. Best results are in \textbf{bold} and second best are \underline{underlined}. All values are mean$\pm$std over 5 runs. LASA consistently outperforms all baselines across all metrics.}
\label{tab:main_results}
\end{table*}
We compare LASA against ten representative baselines covering the major paradigms in heterogeneous graph learning and multi-label graph classification: 
(i) Multi-label graph methods: CorGCN~\cite{bei2025correlation}, TriPer~\cite{gupta2025persona}. 
(ii)Meta-path-based methods: LMSPS~\cite{li2024long}, MAGNN~\cite{fu2020magnn}, HAN~\cite{wang2019heterogeneous}, GTN~\cite{yun2019graph}. 
(iii) Relation-aware methods: PHGT~\cite{lu2024heterogeneous}, SimpleHGN~\cite{lv2021we},  HGT~\cite{hu2020heterogeneous}, RGAT~\cite{busbridge2019relational}.
For baselines originally designed for single-label classification, we replace the final softmax function with independent sigmoid outputs. 
Implementation details are provided in the Appendix~\ref{app:experiment}.

\subsection{Overall Performance}\label{sec:overall}

Table~\ref{tab:main_results} compares LASA with all baselines. LASA achieves the best mean performance across all datasets and evaluation criteria. The advantage is generally more pronounced on Amazon and CITE. Amazon is relatively sparse, where structural evidence may be unevenly distributed across nodes and semantic channels, making node-adaptive anchoring and complementary coverage particularly useful. CITE has a substantially larger and long-tailed label space, increasing the need to distinguish the structural supports of different labels. 
Overall, these results demonstrate the effectiveness and cross-dataset consistency of LASA, while the contributions of its individual designs are examined in subsequent analyses.


\subsection{Scaling to Larger Label Sets}
\begin{figure}[htbp]
    \centering
    \subfigure[Label-set scalability]
    {\includegraphics[width=0.48\linewidth]{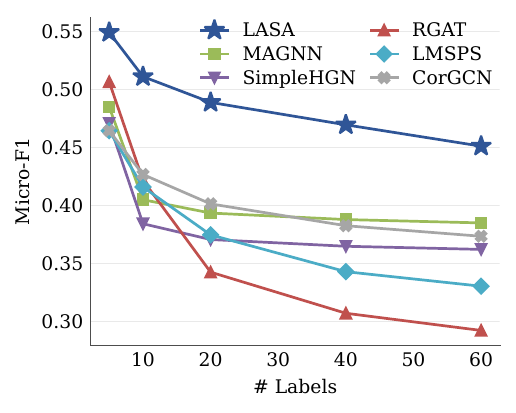}}
    \subfigure[Over-smoothing alleviation]
    {\includegraphics[width=0.48\linewidth]{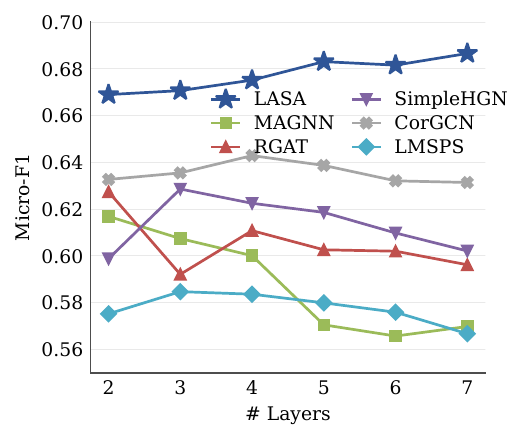}}
    \caption{Performance under (a) expanding label sets and (b) increasing propagation depth.}
    \label{fig:label_scale&smoothing}
\end{figure}

CITE contains 60 labels with a severe long-tailed distribution. We rank the labels by their frequencies in the training set and construct prediction tasks using the top-$n$ labels, where $n\in\{5,10,20,40,60\}$. Increasing $n$ progressively introduces less frequent labels and expands the prediction space. As shown in Figure~\ref{fig:label_scale&smoothing}, all methods degrade as $n$ increases, reflecting the growing difficulty caused by label imbalance and diversity. LASA consistently achieves the strongest performance and exhibits a more gradual decline. This result suggests LASA's node-label adaptive selector prevents rare labels from competing with frequent labels for a shared semantic allocation.

\subsection{Alleviating Over-Smoothing}
Figure~\ref{fig:label_scale&smoothing} (b) evaluates model robustness to increasing propagation depth on IMDB. LASA maintains consistently strong performance as the number of layers increases from 2 to 7. In contrast, the competing methods generally reach their best performance at a shallow or moderate depth and then degrade as additional layers are introduced. This indicates that LASA is less sensitive to deeper propagation and can exploit broader structural context without comparable performance deterioration.



\begin{figure}[]
    \centering
    \subfigure[$\alpha_\theta(v^\star,c,p)$]
    {\includegraphics[width=0.49\linewidth]{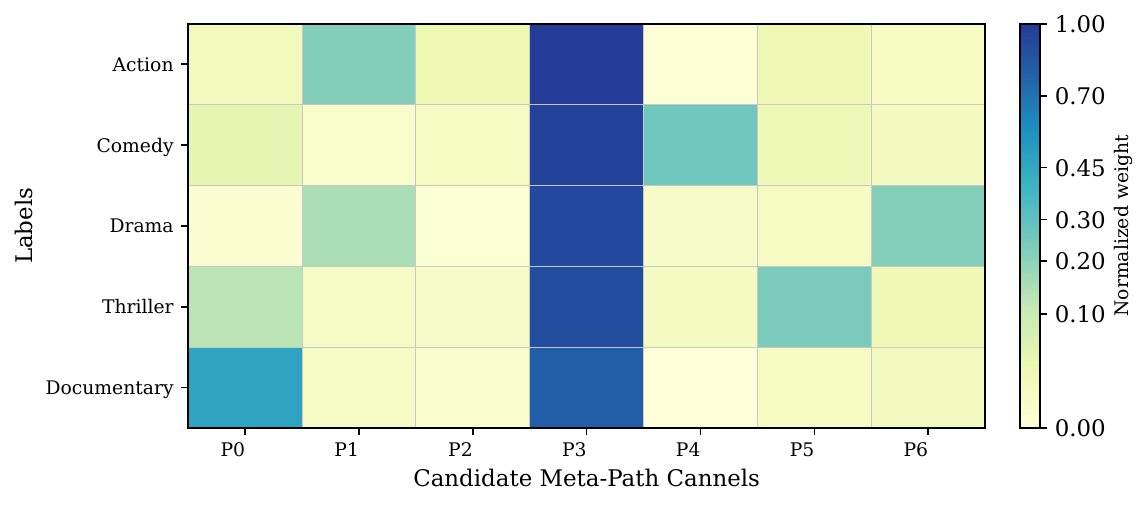}}
    \subfigure[$\alpha_\theta(v,c^\star,p)$]
    {\includegraphics[width=0.46\linewidth]{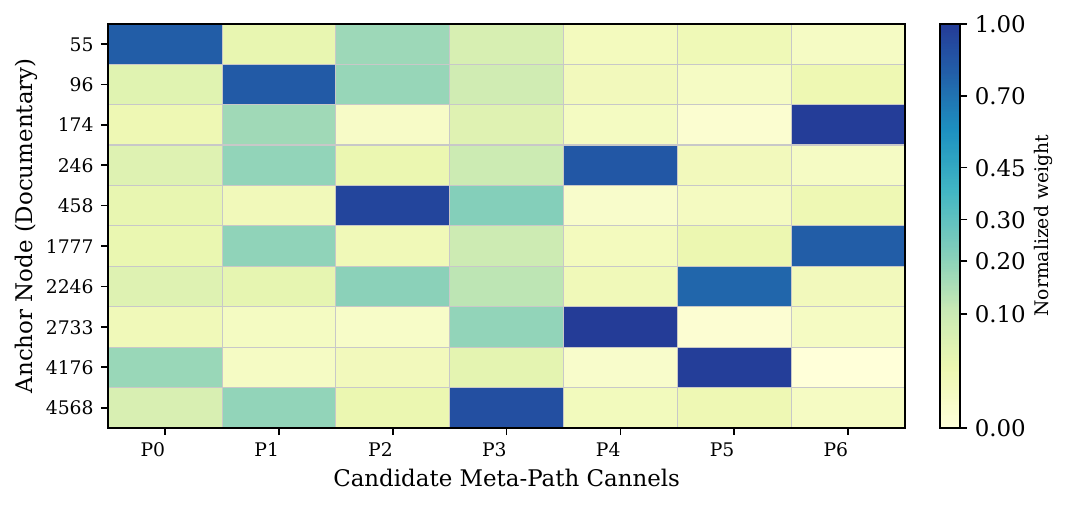}}
  \caption{Learned semantic allocations $\alpha_\theta(v,c,p)$. (a) Cross-label allocations for a fixed target node $v^\star$. (b) Cross-node allocations for the fixed label $c^\star$.}
    \label{fig:e7_selector_mass}
\end{figure}
\begin{figure}[]
    \centering
    \subfigure[Label-support overlap]
    {\includegraphics[width=0.48\linewidth]{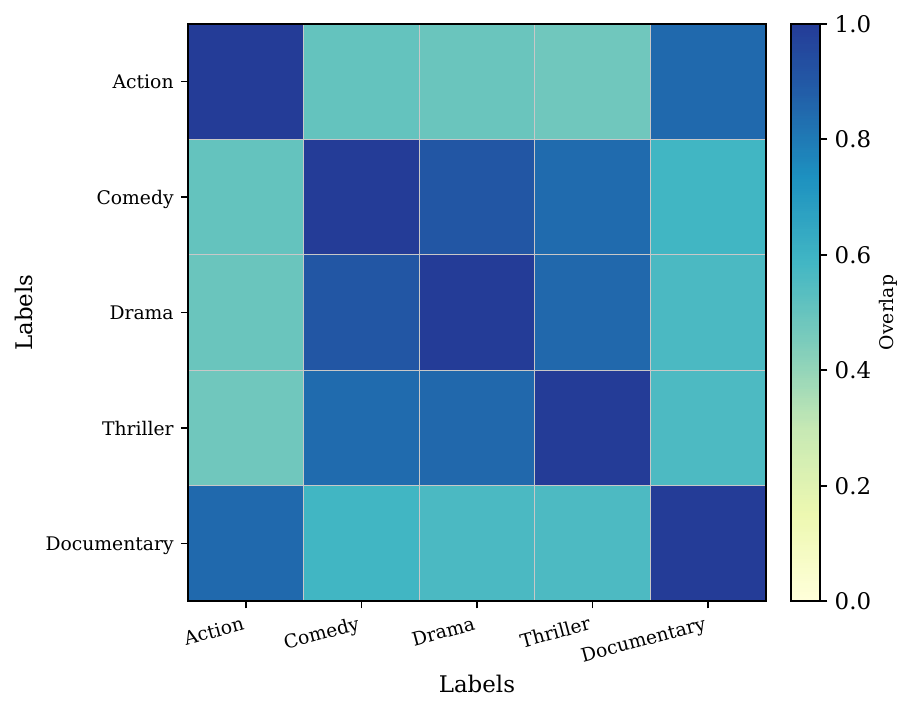}}
    \subfigure[Runtime efficiency]
    {\includegraphics[width=0.43\linewidth]{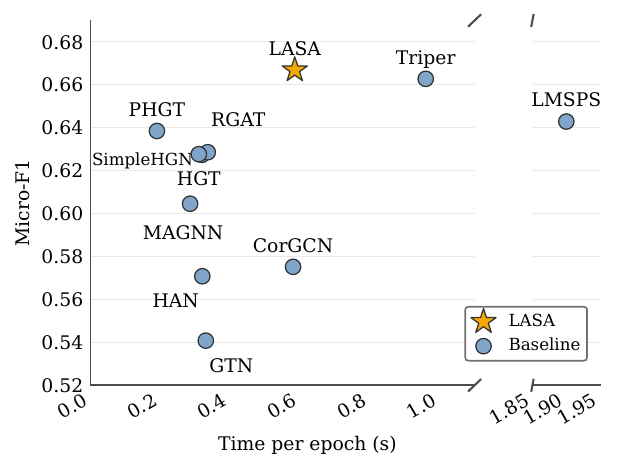}}
    \caption{Label-support overlap and performance-efficiency trade-off.
    (a) Pairwise Jaccard overlap between label-specific semantic supports.
    (b) Performance versus average training time per epoch.
    }
    \label{fig:efficiency_jaccard}
\end{figure}

\subsection{Visualization}

Figure~\ref{fig:e7_selector_mass} further examines the learned semantic allocations. Panel~(a) fixes a target node and varies the label, showing that different labels of the same node emphasize different channels. Panel~(b) fixes the Documentary label and varies the target node, showing that the same label induces different allocations across nodes. Together, these results illustrate both label-specific and node-sensitive semantic selection in LASA.
Figure~\ref{fig:efficiency_jaccard} visualizes the pairwise Jaccard overlap between label-specific path supports on IMDB. For each label $c$, we construct an empirical support $\widehat{\Omega}_c$ from its most dependent candidate paths and compute
$
J(c_i,c_j)=
|\widehat{\Omega}_{c_i}\cap\widehat{\Omega}_{c_j}|
/
|\widehat{\Omega}_{c_i}\cup\widehat{\Omega}_{c_j}|.
$
The results shows that some labels share substantial structural evidence, whereas others depend on less-overlapping channels. This pattern is consistent with the label-support mismatch analyzed in Theorem~\ref{thm:mismatch}.

\subsection{Efficiency Analysis}
We evaluate runtime efficiency of LASA and other baselines on IMDB. As shown in Figure~\ref{fig:efficiency_jaccard} (b), LASA achieves the highest performance with a moderate per-epoch runtime. 
LASA achieves a balance, delivering strong Micro-F1 with only moderate per-epoch overhead.
Overall, these results suggest that LASA has a favorable accuracy-efficiency trade-off.

\subsection{Model Analysis}
\begin{figure}[htbp]
  \centering
  \includegraphics[width=0.96\linewidth]{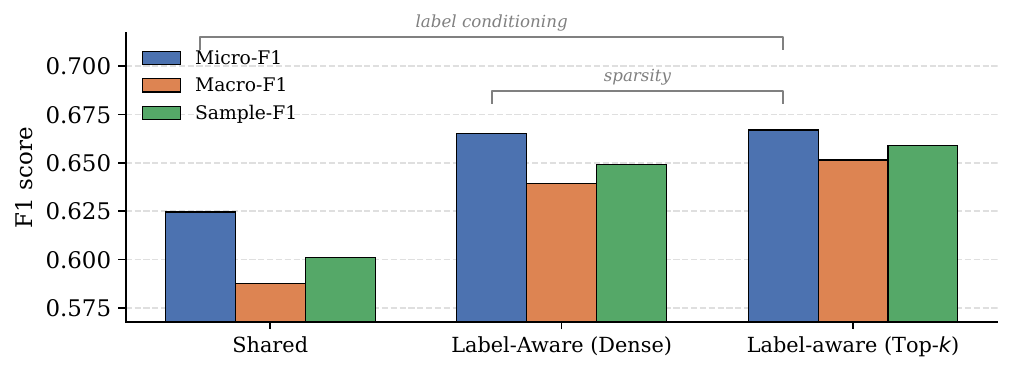}
  \caption{Selector-design ablation study.
  }
  \label{fig:selector_ablation}
\end{figure}

\paragraph{Ablation Study}
We evaluate the key selector and architectural designs of LASA on IMDB. Figure~\ref{fig:selector_ablation} compares three selector variants. Shared uses a label-independent Top-$k$ selector, Label-aware (dense) conditions on the target label but aggregates all candidate channels, and Label-aware (Top-$k$) denotes the full LASA selector. The label-aware Top-$k$ selector outperforms its shared counterpart, supporting the benefit of label-conditioned semantic allocation. It also improves over dense selection, consistent with the motivation for compact semantic anchoring in Theorem~\ref{thm:concentration}.
Table~\ref{tab:design_ablation_main} shows that manually specified meta-paths and candidate-restricted coverage consistently degrade performance. Removing the anchoring branch causes a further clear decline, indicating that global coverage alone cannot replace label-aware structural selection. Overall, automatic pool construction, full-graph coverage, and label-aware sparse anchoring play complementary roles.

\begin{table}[htbp]
\centering
\setlength{\tabcolsep}{6pt}
\renewcommand{\arraystretch}{1.1}
\small
\resizebox{\linewidth}{!}{
\begin{tabular}{lccc}
\toprule
\textbf{Variant} & \textbf{Micro-F1} &\textbf{Macro-F1}& \textbf{Sample-F1}\\
\midrule
Manual candidate pool & 0.5842&0.5213&0.5460 \\
Symmetric coverage on $\mathcal{P}$ & 0.5850 & 0.5641 & 0.5708 \\
Coverage only (w/o anchoring) & 0.6157&0.5964&0.6032\\
Anchoring only (w/o coverage)&0.5713&0.5162&0.5403\\
w/o $\mathcal{L}_{\mathrm{label}}$ &0.6318&0.6061&0.6241\\
w/o $\mathcal{L}_{\mathrm{task}}$&0.3687&0.3540&0.3548\\
\midrule
\textbf{LASA} & \textbf{0.6669}&\textbf{0.6514}&\textbf{0.6591} \\
\bottomrule
\end{tabular}
}
\caption{Model component ablation study.
}
\label{tab:design_ablation_main}
\end{table}

\paragraph{Sensitivity Analysis}
\begin{figure}[htbp]
  \centering
  \subfigure[Low-rank trade-off]
  {\includegraphics[width=0.46\linewidth]{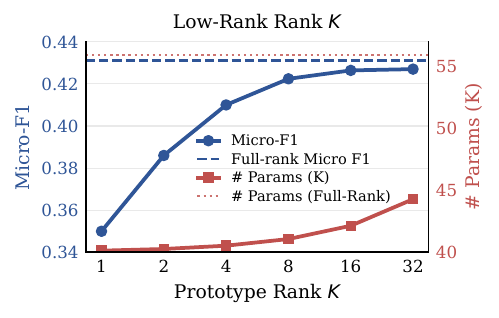}}
  \subfigure[Top-$k$ and pool budget]
  {\includegraphics[width=0.48\linewidth]{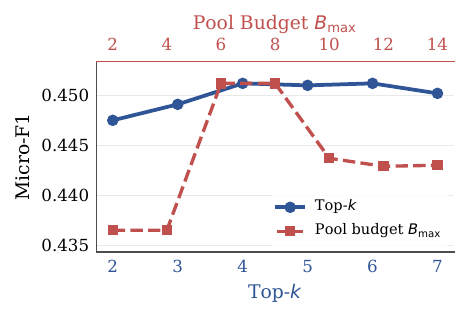}}
  \caption{Sensitivity analysis to (a) the low-rank dimension $K$ , (b) the top-$k$ sparsity level and candidate-pool budget $B_{\max}$.
  }
  \label{fig:parameter_sensitivity}
\end{figure}
We conduct sensitivity analyses on CITE. Its 60-label space induces a large $C\times P$ label-path prior, making the low-rank trade-off particularly informative.
Figure~\ref{fig:parameter_sensitivity} studies the prototype rank $K$, Top-$k$ level $k$, and candidate-pool budget $B_{\max}$ on CITE. Performance improves rapidly as $K$ increases and begins to saturate around $K=8$, while the parameter storage remains below that of the full-rank prior, indicating a favorable performance-parameter trade-off. LASA is stable at moderate Top-$k$ levels, with $k\in[4,6]$ achieving the strongest results. This pattern suggests that selecting too few channels may omit useful evidence, whereas retaining too many may introduce less relevant channels. Similarly, $B_{\max}\in\{6,8\}$ performs best, while smaller or larger pools may respectively limit semantic coverage or introduce redundant candidates. Overall, LASA remains robust across moderate hyperparameter settings. 
More sensitivity results are provided in Appendix~\ref{app:sensitivity}.

\section{Conclusion}
This work studies label-support mismatch in heterogeneous multi-label node classification: different labels of the same node may rely on different structural semantics. We show that, when label-level supports overlap weakly, a normalized semantic selector shared across labels faces a mass-allocation conflict. LASA responds with node-label adaptive sparse anchoring over a finite candidate pool, complemented by label-agnostic full-graph coverage. Across three benchmarks, LASA achieves the best results, consistently outperforming strong baselines. Selector comparisons support label-conditioned over shared allocation and top-$k$ over dense selection within the anchoring branch, while the rank sweep illustrates the low-rank prior's performance-storage trade-off. Together, these results validate both the effectiveness of LASA and the necessity of its central label-aware selection design.
\section*{Acknowledgments}
\bibliography{cite}

\appendix
\section{Theory}\label{app:theory}

This appendix provides complete proofs of Theorems~\ref{thm:mismatch},
\ref{thm:concentration}, and~\ref{thm:lowrank}.

\subsection{Proof of Theorem~\ref{thm:mismatch}}
\label{app:detailed_proofs}
\label{app:thm_mismatch}

\begin{utheorem}[Simultaneous support-mass limit of a shared semantic selector (restatement of Theorem~\ref{thm:mismatch})]
Let $\alpha(\cdot)$ be a normalized semantic distribution shared across the
target labels of node $v$. For two labels $c_1,c_2\in\mathcal C$ and
$\delta\in(0,1]$, let
\begin{equation}
    m_{\alpha}(c_1,c_2)
    =
    \alpha(\Omega_{c_1}\cap\Omega_{c_2})
    =
    1-\delta
\end{equation}
be their selector-dependent reusable overlap mass, and define
\begin{equation}
    \gamma_{\alpha}(c_1,c_2)
    =
    \min\left\{
        \alpha(\Omega_{c_1}),
        \alpha(\Omega_{c_2})
    \right\}.
\end{equation}
Then
\begin{equation}
    \gamma_{\alpha}(c_1,c_2)
    \leq
    1-\frac{\delta}{2}
    <1.
\end{equation}
\end{utheorem}

\begin{proof}
Throughout the proof, node $v$ is fixed, and its dependence in the shared
selector is suppressed for notational simplicity.
For any $S\subseteq\mathcal P$, write
$\alpha(S)=\sum_{p\in S}\alpha(p)$. Set
$A=\Omega_{c_1}$ and $B=\Omega_{c_2}$. Since
$A\cup B\subseteq\mathcal P$ and $\alpha(\mathcal P)=1$, we have
$\alpha(A\cup B)\leq1$. By inclusion-exclusion,
\begin{equation}
\begin{aligned}
    \alpha(A)+\alpha(B)
    &=
    \alpha(A\cup B)+\alpha(A\cap B)\\
    &\leq
    1+\alpha(A\cap B)\\
    &=
    2-\delta.
\end{aligned}
\end{equation}
By the definition of $\gamma_{\alpha}(c_1,c_2)$,
\begin{equation}
    2\gamma_{\alpha}(c_1,c_2)
    \leq
    \alpha(A)+\alpha(B).
\end{equation}
Combining the two inequalities gives
\begin{equation}
    \gamma_{\alpha}(c_1,c_2)
    \leq
    1-\frac{\delta}{2}.
\end{equation}
Since $\delta\in(0,1]$, the upper bound is strictly smaller than one. If
$A\cap B=\varnothing$, then $\delta=1$ and
\begin{equation}
    \gamma_{\alpha}(c_1,c_2)\leq\frac{1}{2}.
\end{equation}
\end{proof}

\subsection{Proof of Theorem~\ref{thm:concentration}}
\label{app:thm_concentration}

\begin{utheorem}[Restatement of Theorem~\ref{thm:concentration}]
Fix a node-label pair $(v,c)$, let
$P_v=|\mathcal P_v|$, and suppose $1\leq k<P_v$. Define
\begin{equation}
    S_k^\star(v,c)
    =
    \operatorname{TopK}_{p\in\mathcal P_v}
    \rho^\star(v,c,p),
\end{equation}
and let
\begin{equation}
    \mathcal K_{v,c}
    =
    \operatorname{TopK}_{p\in\mathcal P_v}
    s_\theta(v,c,p).
\end{equation}
Let
$\rho^\star_{(1)}\geq\cdots\geq\rho^\star_{(P_v)}$
be the ordered latent relevance scores and define
\begin{equation}
    \Delta_k
    =
    \rho^\star_{(k)}-\rho^\star_{(k+1)}.
\end{equation}
If
\begin{equation}
    \left|
        s_\theta(v,c,p)-\rho^\star(v,c,p)
    \right|
    \leq\varepsilon,    
    \forall p\in\mathcal P_v,
\end{equation}
and $\Delta_k>2\varepsilon$, then
\begin{equation}
    \mathcal K_{v,c}=S_k^\star(v,c)
\end{equation}
and
\begin{equation}
    \sum_{p\in S_k^\star(v,c)}
    \widetilde{\alpha}_\theta(v,c,p)
    \geq
    \left[
        1+
        \frac{P_v-k}{k}
        \exp\left(
            -\frac{\Delta_k-2\varepsilon}{\tau}
        \right)
    \right]^{-1}.
\end{equation}
\end{utheorem}

\begin{proof}
Let $S=S_k^\star(v,c)$ and
$\overline S=\mathcal P_v\setminus S$. For every
$p\in S$ and $q\in\overline S$,
\begin{equation}
    \rho^\star(v,c,p)-\rho^\star(v,c,q)
    \geq
    \Delta_k.
\end{equation}
The uniform approximation assumption therefore gives
\begin{equation}
\begin{aligned}
    s_\theta(v,c,p)-s_\theta(v,c,q)
    &\geq
    \rho^\star(v,c,p)-\rho^\star(v,c,q)-2\varepsilon\\
    &\geq
    \Delta_k-2\varepsilon.
\end{aligned}
\end{equation}
Since $\Delta_k-2\varepsilon>0$, every channel in $S$ has a strictly
larger learned score than every channel in $\overline S$. Hence
\begin{equation}
    \mathcal K_{v,c}=S_k^\star(v,c).
\end{equation}

Set $\Gamma=\Delta_k-2\varepsilon$. For $p\in S$ and
$q\in\overline S$, the dense pre-selection distribution satisfies
\begin{equation}
    \frac{
        \widetilde{\alpha}_\theta(v,c,p)
    }{
        \widetilde{\alpha}_\theta(v,c,q)
    }
    =
    \exp\left(
        \frac{
            s_\theta(v,c,p)-s_\theta(v,c,q)
        }{\tau}
    \right)
    \geq
    \exp\left(\frac{\Gamma}{\tau}\right).
\end{equation}
Let
\begin{equation}
    a
    =
    \sum_{p\in S}
    \widetilde{\alpha}_\theta(v,c,p),
    b
    =
    \sum_{q\in\overline S}
    \widetilde{\alpha}_\theta(v,c,q)
    =
    1-a.
\end{equation}
Summing the pairwise inequality over
$S\times\overline S$ yields
\begin{equation}
    kb
    \leq
    (P_v-k)
    \exp\left(-\frac{\Gamma}{\tau}\right)a.
\end{equation}
Substituting $b=1-a$ and rearranging gives
\begin{equation}
\begin{aligned}
    k(1-a)
    &\leq
    (P_v-k)
    \exp\left(-\frac{\Gamma}{\tau}\right)a,\\
    a
    &\geq
    \left[
        1+
        \frac{P_v-k}{k}
        \exp\left(-\frac{\Gamma}{\tau}\right)
    \right]^{-1}.
\end{aligned}
\end{equation}
Substituting $\Gamma=\Delta_k-2\varepsilon$ proves the stated bound.
\end{proof}

\subsection{Proof of Theorem~\ref{thm:lowrank}}
\label{app:thm_lowrank}

\begin{utheorem}[Restatement of Theorem~\ref{thm:lowrank}]
Let $R\in\mathbb R^{C\times P}$ have singular values
$\sigma_1\geq\sigma_2\geq\cdots\geq0$, and let $K$ be an integer satisfying
$1\leq K\leq\min(C,P)$. Let $R_K$ be a truncated-SVD best rank-$K$
approximation of $R$ in Frobenius norm. Then
\begin{equation}
    \left\|R-R_K\right\|_F
    =
    \left(
        \sum_{i>K}\sigma_i^2
    \right)^{1/2}.
\end{equation}
\end{utheorem}

\begin{proof}
Let
\begin{equation}
    R
    =
    U\Sigma V^\top
    =
    \sum_{i=1}^{\min(C,P)}
    \sigma_i u_i v_i^\top
\end{equation}
be a singular value decomposition of $R$. Its rank-$K$ truncated
singular value decomposition is
\begin{equation}
    R_K
    =
    U_K\Sigma_KV_K^\top
    =
    \sum_{i=1}^{K}
    \sigma_i u_i v_i^\top.
\end{equation}
By the Eckart-Young-Mirsky theorem,
\begin{equation}
    \min_{\operatorname{rank}(X)\leq K}
    \|R-X\|_F^2
    =
    \|R-R_K\|_F^2
    =
    \sum_{i>K}\sigma_i^2.
\end{equation}
Taking square roots gives
\begin{equation}
    \|R-R_K\|_F
    =
    \left(
        \sum_{i>K}\sigma_i^2
    \right)^{1/2}.
\end{equation}
Consequently, the rank-$K$ approximation error is small when the discarded
singular-value energy $\sum_{i>K}\sigma_i^2$ is small.

Define
\begin{equation}
    \Phi^\star
    =
    U_K\Sigma_K^{1/2}
    \in\mathbb R^{C\times K},
    \Psi^\star
    =
    V_K\Sigma_K^{1/2}
    \in\mathbb R^{P\times K}.
\end{equation}
Then
\begin{equation}
    R_K
    =
    \Phi^\star(\Psi^\star)^\top.
\end{equation}
This construction shows that a best rank-$K$ approximation can be represented
in the factorized form used by the label-path prior.

A full label-path prior in $\mathbb R^{C\times P}$ contains $CP$ trainable
parameters, whereas its two factors contain
\begin{equation}
    CK+PK=K(C+P)
\end{equation}
trainable parameters. Therefore, the factorized prior reduces parameter
storage whenever
\begin{equation}
    K(C+P)<CP,
\end{equation}
or equivalently,
\begin{equation}
    K<\frac{CP}{C+P}.
\end{equation}
\end{proof}

The result characterizes the approximation capacity and parameter storage of
the rank-$K$ factorization. It does not assert that joint gradient-based
training necessarily recovers the truncated-SVD solution
$\Phi^\star(\Psi^\star)^\top$.

\section{Detailed Methods}\label{app:method}

\subsection{Candidate Semantic Pool Construction}
\label{app:candidate_pool}

Before model training, LASA constructs the shared candidate pool in
Eq.~\eqref{eq:candidate_pool} through schema-constrained enumeration, coverage
screening, relevance ranking, and redundancy-aware selection.  All
label-dependent statistics are computed from the training split.

\paragraph{Candidate enumeration and statistics.}
We enumerate schema-valid relation sequences $p=(r_1,\ldots,r_{\ell_p})$ that
start and end at the target node type and satisfy
$1\leq\ell_p\leq L_{\max}$.  Relation direction is part of the path identity,
and duplicate ordered relation sequences are removed.

For a target node $v$ and path $p$, let $\mathcal N_p(v)$ be the set of distinct
endpoints of the target node type reachable from $v$ along $p$.  Duplicate path
instances terminating at the same endpoint are counted once.  The corresponding
binary endpoint matrix is
\begin{equation}
    (M_p)_{v,u}
    =
    \mathbf{1}\!\left[u\in\mathcal N_p(v)\right],
    v,u\in\mathcal V_T.
    \label{eq:app_binary_endpoint_matrix}
\end{equation}
If $A_r$ is the adjacency matrix of relation $r$, $M_p$ is obtained by
Booleanizing $A_{r_1}\cdots A_{r_{\ell_p}}$ and retaining rows and columns of
the target node type.  Following Figure~\ref{fig:label_path_correlation}, the
path feature is
\begin{equation}
    X_p(v)
    =
    \log\!\left(1+|\mathcal N_p(v)|\right).
    \label{eq:app_path_feature}
\end{equation}

\paragraph{Coverage screening and relevance ranking.}
Let $\mathcal V_T^{\mathrm{tr}}$ be the training target nodes.  Coverage
screening removes paths with insufficient training support for reliable
relevance estimation.  The global coverage of $p$ is
\begin{equation}
    \operatorname{cov}_{g}(p)
    =
    \frac{1}{|\mathcal V_T^{\mathrm{tr}}|}
    \sum_{v\in\mathcal V_T^{\mathrm{tr}}}
    \mathbf{1}\!\left[\mathcal N_p(v)\neq\varnothing\right].
    \label{eq:app_global_coverage}
\end{equation}
To retain paths concentrated on less frequent labels, we additionally compute
label-conditional coverage with a minimum positive-support threshold:
\begin{align}
    \operatorname{cov}_{\ell}(p\mid c)
    & =
    \frac{
        \sum_{v\in\mathcal V_T^{\mathrm{tr}}}
        y_{v,c}\mathbf{1}\!\left[\mathcal N_p(v)\neq\varnothing\right]
    }{
        \sum_{v\in\mathcal V_T^{\mathrm{tr}}}y_{v,c}
    },
    \label{eq:app_label_conditional_coverage}\\
    n_{\mathrm{pos}}(c,p)
    & =
    \sum_{v\in\mathcal V_T^{\mathrm{tr}}}
    y_{v,c}\mathbf{1}\!\left[\mathcal N_p(v)\neq\varnothing\right].
    \label{eq:app_active_positive_count}
\end{align}
The coverage-admissible candidate set is
\begin{equation}
\begin{aligned}
    \mathcal P_{\mathrm{cov}}
    =\bigl\{p:\ &\operatorname{cov}_{g}(p)\geq\tau_g
    \ \lor\ \exists c\in\mathcal C:\ \\
    &\operatorname{cov}_{\ell}(p\mid c)\geq\tau_{\ell}
    \ \land\ n_{\mathrm{pos}}(c,p)\geq m_{\min}\bigr\}.
\end{aligned}
    \label{eq:app_coverage_admissible_pool}
\end{equation}

Let $Y_c=(y_{v,c})_{v\in\mathcal V_T^{\mathrm{tr}}}$ and
$X_p=(X_p(v))_{v\in\mathcal V_T^{\mathrm{tr}}}$.  We use the positive Pearson
correlation between the training labels and the path feature as an empirical
label-path relevance score:
\begin{equation}
    R^{\mathrm{emp}}_{c,p}
    =\max\!\{0,\operatorname{corr}(Y_c,X_p)\}.
    \label{eq:app_positive_pearson}
\end{equation}
We set $R^{\mathrm{emp}}_{c,p}=0$ when either variable has zero variance.  This
empirical score is used for candidate ranking.  The path-level relevance is
\begin{equation}
    r(p)=\max_{c\in\mathcal C}R^{\mathrm{emp}}_{c,p}.
    \label{eq:app_path_relevance}
\end{equation}
The global and per-label shortlists are selected from
$\mathcal P_{\mathrm{cov}}$:
\begin{equation}
\begin{aligned}
    \mathcal P_{\mathrm{global}}
    &=
    \operatorname{Top}_{b_g}
    \bigl\{p\in\mathcal P_{\mathrm{cov}}:r(p)\bigr\},\\
    \mathcal P_c
    &=
    \operatorname{Top}_{b_{\ell}}
    \bigl\{p\in\mathcal P_{\mathrm{cov}}:R^{\mathrm{emp}}_{c,p}\bigr\}.
\end{aligned}
\label{eq:app_candidate_shortlists}
\end{equation}
Here, $\operatorname{Top}_b$ returns the $b$ highest-scoring paths.  Per-label
shortlists retain candidates associated with less frequent labels.

\paragraph{Redundancy and cost.}
We merge and deduplicate the shortlists to obtain
$\mathcal U=\operatorname{Dedup}(\mathcal P_{\mathrm{global}}\cup
\bigcup_{c\in\mathcal C}\mathcal P_c)$.  For each $p\in\mathcal U$, let
$A_p=\{v\in\mathcal V_T^{\mathrm{tr}}:\mathcal N_p(v)\neq\varnothing\}$.
We define redundancy as the product of reachability overlap and label-profile
similarity:
\begin{equation}
    \operatorname{red}(p,q)
    =
    \frac{|A_p\cap A_q|}{|A_p\cup A_q|}
    \operatorname{cos}
    \left(R^{\mathrm{emp}}_{:,p},R^{\mathrm{emp}}_{:,q}\right).
    \label{eq:app_path_redundancy}
\end{equation}
The cosine is set to zero if either profile has zero norm.  Path cost combines
normalized path length and endpoint-matrix size:
\begin{equation}
\begin{aligned}
    \operatorname{cost}(p)
    ={}&
    \omega\frac{\ell_p}{L_{\max}}
    +(1-\omega)
    \frac{
        \log\!\left(1+\operatorname{nnz}(M_p)\right)
    }{
        \max_{q\in\mathcal U}
        \log\!\left(1+\operatorname{nnz}(M_q)\right)
    }.
\end{aligned}
\label{eq:app_path_cost}
\end{equation}

\paragraph{Budgeted selection.}
For a current selected set $S\subseteq\mathcal U$, define
\begin{equation}
\begin{split}
    \operatorname{MMR}(p\mid S)
    ={}&
        r(p)
        -\lambda_{\mathrm{red}}
        \max_{q\in S}\operatorname{red}(p,q)\\
        &-\lambda_{\mathrm{cost}}\operatorname{cost}(p).
\end{split}
\label{eq:app_mmr_score}
\end{equation}
Starting from an empty set, where the redundancy term is zero, we greedily add
the candidate with the largest MMR score until $B_{\max}$ paths have been
selected or $\mathcal U$ is exhausted.  The resulting shared pool $\mathcal P$
contains at most $B_{\max}$ paths.

\subsection{Detailed Label-Aware Selector}
\label{app:label_aware_selector}

For each target node-label pair and anchoring layer, endpoint attention first
normalizes within each candidate path, and selector weights then normalize
across candidate paths.

\paragraph{Label-conditioned local channel representation.}
For a retained candidate $p\in\mathcal P$, the endpoint set $\mathcal N_p(v)$ is
the deduplicated reachability set constructed in
Appendix~\ref{app:candidate_pool}.  At layer $l$, endpoint compatibility is
computed by additive attention and normalized within the path:
\begin{equation}
\gamma_{v,u}^{p,c,(l)}
=
\operatorname{softmax}_{u\in\mathcal N_p(v)}
\left(
e_{v,u}^{p,c,(l)}
\right),
\label{eq:app_channel_attention}
\end{equation}
where
\begin{equation}
e_{v,u}^{p,c,(l)}
=
\resizebox{0.85\linewidth}{!}{$
\operatorname{LeakyReLU}
\left(
(a_{\mathrm{att}}^{(l)})^\top
\left[
W_{\mathrm{att}}^{(l)}h_{v,c}^{(l-1)}
\Vert
W_{\mathrm{att}}^{(l)}h_{u,c}^{(l-1)}
\Vert
W_r^{(l)}r_p
\right]
\right)
$}.
\end{equation}
Here, $r_p\in\mathbb R^d$ is a learned path signature.
The resulting local channel representation is
\begin{equation}
    h_{p,c}^{(l)}(v)
    =
    \operatorname{LN}\!\left(
        \sigma\!\left(
            \sum_{u\in\mathcal N_p(v)}
            \gamma_{v,u}^{p,c,(l)}
            W^{\mathrm{ch},(l)}h_{u,c}^{(l-1)}
        \right)
    \right).
    \label{eq:app_channel_representation}
\end{equation}
If $\mathcal N_p(v)=\varnothing$, this aggregation is not evaluated and we set
$h_{p,c}^{(l)}(v)=\mathbf 0$.

\paragraph{Shared scorer and learnable label-path prior.}
Each label embedding $e_c$ produces a selector query, while the current node,
its local channel representation, and the path signature produce a key:
\begin{align}
    q_c^{\mathrm{sel},(l)}
    &=W_Q^{\mathrm{sel},(l)}e_c,
    \label{eq:app_selector_query}\\
    k_{v,c,p}^{\mathrm{sel},(l)}
    &=W_K^{\mathrm{sel},(l)}
    \left[
        h_{v,c}^{(l-1)}
        \Vert h_{p,c}^{(l)}(v)
        \Vert r_p
    \right].
    \label{eq:app_selector_key}
\end{align}
Within each layer, the attention and selector projections are shared across
labels and paths.

We use the empirical relevance matrix $R^{\mathrm{emp}}\in\mathbb R^{C\times P}$,
restricted to the final pool, to initialize the trainable label-path prior.
IMDB and Amazon use the full table, whereas CITE uses its rank-$K$
approximation:
\begin{equation}
    B^{(0)}=\lambda_R R^{\mathrm{emp}}.
    \label{eq:app_prior_initialization}
\end{equation}
For CITE, let $B=\Phi\Psi^\top$ and let
$R_K^{\mathrm{emp}}=U_K\Sigma_KV_K^\top$ be the truncated singular value
decomposition of $R^{\mathrm{emp}}$.  The factors are initialized by
\begin{equation}
\begin{aligned}
    \Phi^{(0)}
    &=\sqrt{\lambda_R}\,U_K\Sigma_K^{1/2},\\
    \Psi^{(0)}
    &=\sqrt{\lambda_R}\,V_K\Sigma_K^{1/2}.
\end{aligned}
\label{eq:app_lowrank_prior_initialization}
\end{equation}
The initialized prior is optimized jointly with the model.

\paragraph{Reachability-masked label-node-path score.}
Define
\begin{equation}
    \mathcal P_v
    =
    \{p\in\mathcal P:\mathcal N_p(v)\neq\varnothing\},
    m_{v,p}
    =
    \begin{cases}
        0, & p\in\mathcal P_v,\\
        -\infty, & p\notin\mathcal P_v.
    \end{cases}
    \label{eq:app_reachability_mask}
\end{equation}
For each $(v,c,p)$, the selector score is
\begin{equation}
    s_\theta^{(l)}(v,c,p)
    =
    \frac{
        (q_c^{\mathrm{sel},(l)})^\top
        k_{v,c,p}^{\mathrm{sel},(l)}
    }{\sqrt d}
    +B_{c,p}+m_{v,p}.
    \label{eq:app_selector_score}
\end{equation}
When $\mathcal P_v\neq\varnothing$, the dense pre-selection distribution is
normalized over reachable paths only:
\begin{equation}
    \widetilde{\alpha}_\theta^{(l)}(v,c,p)
    =
    \operatorname{softmax}_{p\in\mathcal P_v}
    \!\left(s_\theta^{(l)}(v,c,p)/\tau\right).
    \label{eq:app_dense_selector}
\end{equation}
Here, $\tau>0$ is the selector temperature, and
$\widetilde{\alpha}_\theta^{(l)}(v,c,p)=0$ for $p\notin\mathcal P_v$.

\paragraph{Layer-wise hard Top-$k$ allocation.}
The selector recomputes its scores and selected support at every layer.  For a
node with at least one reachable path, let
\begin{equation}
    \mathcal K_{v,c}^{(l)}
    =
    \operatorname{Top}_{\min\{k,|\mathcal P_v|\}}
    \left\{
        s_\theta^{(l)}(v,c,p):p\in\mathcal P_v
    \right\}.
    \label{eq:app_topk_support}
\end{equation}
We retain the top $\min\{k,|\mathcal P_v|\}$ reachable paths and renormalize
their weights:
\begin{equation}
    \alpha_\theta^{(l)}(v,c,p)
    =
    \begin{cases}
        \displaystyle
        \frac{
            \widetilde{\alpha}_\theta^{(l)}(v,c,p)
        }{
            \sum_{q\in\mathcal K_{v,c}^{(l)}}
            \widetilde{\alpha}_\theta^{(l)}(v,c,q)
        },
        & p\in\mathcal K_{v,c}^{(l)},\\[3mm]
        0, & \text{otherwise}.
    \end{cases}
    \label{eq:app_hard_topk_selector}
\end{equation}
The label- and node-specific semantic anchor is
\begin{equation}
    h_{v,c}^{\mathrm{anc},(l)}
    =
    \sum_{p\in\mathcal K_{v,c}^{(l)}}
    \alpha_\theta^{(l)}(v,c,p)h_{p,c}^{(l)}(v).
    \label{eq:app_anchor_output}
\end{equation}
If $\mathcal P_v=\varnothing$, we set
$h_{v,c}^{\mathrm{anc},(l)}=\mathbf 0$.

\subsection{Training-Set Label Co-occurrence Regularization}
\label{app:label_cooccurrence}

\paragraph{Label co-occurrence target.}
We compute the co-occurrence target once from the training split.  For
each label $c\in\mathcal C$, define its positive support as
\begin{equation}
    \mathcal V_c^{+}
    =
    \left\{
        v\in\mathcal V_T^{\mathrm{tr}}:y_{v,c}=1
    \right\}.
    \label{eq:app_label_positive_support}
\end{equation}
The label co-occurrence matrix is the pairwise Jaccard similarity between these
supports:
\begin{equation}
    G_{c,c'}
    =
    \begin{cases}
        \displaystyle
        \frac{
            |\mathcal V_c^{+}\cap\mathcal V_{c'}^{+}|
        }{
            |\mathcal V_c^{+}\cup\mathcal V_{c'}^{+}|
        },
        & |\mathcal V_c^{+}\cup\mathcal V_{c'}^{+}|>0,\\[3mm]
        0,
        & \text{otherwise}.
    \end{cases}
    \label{eq:app_label_graph_jaccard}
\end{equation}
This yields a symmetric matrix $G\in[0,1]^{C\times C}$.

\paragraph{Embedding-similarity alignment.}
Let $e_c\in\mathbb R^d$ be the trainable embedding of label $c$.  We form the
embedding-similarity matrix $S\in[-1,1]^{C\times C}$ by
\begin{equation}
    S_{c,c'}
    =
    \operatorname{cos}(e_c,e_{c'})
    =
    \frac{
        e_c^\top e_{c'}
    }{
        \max\!\left\{\|e_c\|_2\|e_{c'}\|_2,\epsilon\right\}
    },
    \label{eq:app_label_embedding_similarity}
\end{equation}
with numerical-stability constant $\epsilon>0$.  The regularizer aligns the
learned similarity matrix with the fixed co-occurrence target:
\begin{equation}
    \mathcal L_{\mathrm{label}}
    =
    \frac{1}{C^2}\|S-G\|_F^2
    =
    \frac{1}{C^2}
    \sum_{c=1}^{C}\sum_{c'=1}^{C}
    \left(S_{c,c'}-G_{c,c'}\right)^2.
    \label{eq:label_reg}
\end{equation}
Gradients from $\mathcal L_{\mathrm{label}}$ update the shared label embeddings.

\section{Detailed Experiment}\label{app:experiment}

\subsection{Experimental Protocol}\label{app:experimental_protocol}

\paragraph{Datasets and preprocessing.}
Table~\ref{tab:dataset_schema} summarizes the heterogeneous schemas used in the experiments, with target node types shown in bold; the corresponding graph sizes are reported in Table~\ref{tab:dataset_info}.
Every node type is represented by a 128-dimensional BERT encoding.
For CITE, labels occurring fewer than 10 times are removed, leaving 60 labels.
Target nodes are randomly partitioned into training, validation, and test sets with a 60/20/20 ratio.

\begin{table}[htbp]
\centering
\footnotesize
\renewcommand{\arraystretch}{1.08}
\begin{tabular}{@{}p{0.12\linewidth}p{0.29\linewidth}p{0.41\linewidth}p{0.08\linewidth}@{}}
\toprule
\textbf{Dataset} & \textbf{Node types} & \textbf{Relations} \\
\midrule
IMDB & \textbf{Movie}, Actor, Director, Keyword & Movie-Actor, Movie-Director, Movie-Keyword  \\
Amazon & \textbf{User}, Product, Persona & User-Product, Product-Persona  \\
CITE & \textbf{Paper}, Author, Substrate, Keyword & Paper-Author, Paper-Substrate, Paper-Paper, Paper-Keyword \\
\bottomrule
\end{tabular}
\caption{Dataset schemas used in the experiments.}
\label{tab:dataset_schema}
\end{table}
\begin{table}[htbp]
\centering
\footnotesize
\setlength{\tabcolsep}{3pt}
\renewcommand{\arraystretch}{1.08}
\begin{tabular}{@{}p{0.25\linewidth}p{0.69\linewidth}@{}}
\toprule
\textbf{Scope} & \textbf{Configuration} \\
\midrule
Common architecture & Hidden dimension 64; 2 coverage layers; 8 coverage heads; dropout 0.2. \\
Candidate selection & $L_{\max}=4$; $B_{\max}=8$; Top-$k$ level $k=5$. \\
Optimization & Learning rate 0.001; weight decay 0.0001; $\tau=1.0$; $\lambda_{\mathrm{label}}=0.1$; patience 20; 100 epochs; full-batch training. \\
IMDB and Amazon & Full-rank label-path prior. \\
CITE & Low-rank label-path prior with rank $K=8$. \\
\bottomrule
\end{tabular}
\caption{LASA configuration. The common settings are shared by IMDB, Amazon, and CITE.}
\label{tab:lasa_config}
\end{table}

\paragraph{Training and evaluation.}
LASA and all baselines are trained with binary cross-entropy (BCE).
For methods originally designed for single-label classification, the final softmax is replaced by independent sigmoid outputs.
Predictions are obtained with a threshold of 0.5.
Early stopping and checkpoint selection are based on validation BCE loss.
Each method is run five times with independently sampled random seeds, and the tables report the mean and standard deviation.

\paragraph{Software and hardware.}
The experiments use PyTorch 2.2.1 with CUDA 11.8, DGL 2.4.0 with CUDA 11.8, NumPy 1.24.2, and scikit-learn 1.3.2.
Every run is executed on one NVIDIA A100 GPU with 80~GB memory.

\subsection{Baseline and LASA Configurations}\label{app:model_configurations}

All methods are evaluated under the same multi-label protocol, using BCE loss and five independent runs.
Table~\ref{tab:baseline_config} lists the remaining method-specific settings.

\begin{table*}[htbp]
\centering
\footnotesize
\setlength{\tabcolsep}{3pt}
\renewcommand{\arraystretch}{1.08}
\begin{tabular}{@{}p{0.13\textwidth}p{0.80\textwidth}@{}}
\toprule
\textbf{Method} & \textbf{Configuration} \\
\midrule
HAN~\cite{wang2019heterogeneous} & Learning rate 0.005; weight decay 0.001; dropout 0.6; hidden/output dimensions 64/16; 2 layers; 8/8 attention heads; batch size 5120; fanout 5; patience 100; 200 epochs; mini-batch training. \\
MAGNN~\cite{fu2020magnn} & Learning rate 0.005; weight decay 0.001; dropout 0.3; hidden dimension 16; 2 layers; 8 heads; RotateE encoder; batch size 512; 10 samples; patience 50; 200 epochs. \\
GTN~\cite{yun2019graph} & Learning rate 0.005; weight decay 0.001; hidden/output dimensions 128/16; 2 channels; 2 layers; patience 10; 50 epochs; full-batch training; identity mapping, embedding normalization, and adaptive learning rate enabled. \\
LMSPS~\cite{li2024long} & Learning rate 0.001; weight decay 0; hidden dimension 512; dropout 0.45; input dropout 0.1; batch size 10000; 5 hops; 4 second-stage layers; patience 50; 200 epochs; automatic mixed precision enabled.  \\
RGAT~\cite{busbridge2019relational} & Learning rate 0.001; weight decay 0.0001; dropout 0.4; hidden dimension 16; 3 layers; 3 heads; batch size 5120; fanout 5; patience 40; 350 epochs. \\
HGT~\cite{hu2020heterogeneous} & Learning rate 0.001; weight decay 0.0001; dropout 0.4; hidden/output dimensions 64/16; 2 layers; 8 heads; batch size 5120; fanout 5; patience 40; 500 epochs; mini-batch training. \\
SimpleHGN~\cite{lv2021we} & Learning rate 0.001; weight decay $5\times10^{-4}$; feature dropout 0.2; hidden dimension 16; 2 layers; 8 heads; edge dimension 64; $\beta=0.05$; residual connections enabled; batch size 2048; fanout 5; patience 100; 500 epochs. \\
PHGT~\cite{lu2024heterogeneous} & Learning rate 0.0001; weight decay 0; hidden dimension 256; 3 layers; 4 heads; dropout 0.4; batch size 64; temperature 2.0; node/path lengths 64/32; patience 50; 1000 epochs.  \\
CorGCN~\cite{bei2025correlation} & Learning rate 0.001; weight decay $10^{-6}$; dropout 0.3; hidden dimension 64; 2 layers; 3 heads; batch size 4096; $\tau=1.0$; patience 100; 1500 epochs. \\
TriPer~\cite{gupta2025persona} & Learning rate 0.001; weight decay $10^{-5}$; dropout 0.5; hidden and edge dimensions 768; 3 layers; 2 heads; batch size 8; patience 7; early-stopping parameter 30; 2000 epochs. \\
\bottomrule
\end{tabular}
\caption{Method-specific configurations of the baselines.}
\label{tab:baseline_config}
\end{table*}

LASA uses the common configuration in Table~\ref{tab:lasa_config} on all three datasets.
IMDB and Amazon use the full-rank label-path prior, whereas CITE uses its rank-8 factorization.

\subsection{Candidate-Channel Mapping for Figure 4}\label{app:fig4_mapping}

Figure~\ref{fig:e7_selector_mass} uses the channel indices listed in Table~\ref{tab:fig4_channel_mapping}.
The candidate enumeration and filtering procedure is defined in Appendix~\ref{app:candidate_pool}; all label-dependent candidate statistics are computed from the training labels only.

\begin{table}[htbp]
\centering
\small
\setlength{\tabcolsep}{4pt}
\renewcommand{\arraystretch}{1.08}
\resizebox{\linewidth}{!}{
\begin{tabular}{cl}
\toprule
\textbf{Channel} & \textbf{Schema-level path} \\
\midrule
$P_0$ & \texttt{movie-contain-keyword-in-movie} \\
$P_1$ & \texttt{movie-contain-keyword-rev\_contain-movie} \\
$P_2$ & \texttt{movie-rev\_in-keyword-in-movie} \\
$P_3$ & \texttt{movie-rev\_in-keyword-rev\_contain-movie} \\
$P_4$ & \texttt{movie-directed\_by-director-direct-movie} \\
$P_5$ & \texttt{movie-directed\_by-director-rev\_directed\_by-movie} \\
$P_6$ & \texttt{movie-rev\_direct-director-direct-movie} \\
\bottomrule
\end{tabular}
}
\caption{Candidate-channel indices used in Figure~\ref{fig:e7_selector_mass}.}
\label{tab:fig4_channel_mapping}
\end{table}

\section{Related Work}\label{sec:related}

\paragraph{Meta-path-based HGNNs.}
Meta-path-based HGNNs encode high-order typed relations through predefined or learned semantic structures. metapath2vec~\cite{dong2017metapath2vec} uses meta-path-guided random walks to learn heterogeneous network embeddings. HAN~\cite{wang2019heterogeneous} aggregates meta-path-specific neighborhoods and combines them through semantic attention, while MAGNN~\cite{fu2020magnn} additionally encodes intermediate nodes along each path. GTN~\cite{yun2019graph} learns soft edge-type compositions to construct task-dependent meta-path-like graphs, DiffMG~\cite{ding2021diffmg} searches a richer meta-graph space through differentiable architecture search, and LMSPS~\cite{li2024long} samples and evaluates long-range meta-paths on large heterogeneous graphs. These methods learn, weight, or search semantic structures for a task or node representation, but do not explicitly allocate a separate normalized channel distribution to each node-label pair.

\paragraph{Meta-path-free relation-aware HGNNs.}
Relation-aware HGNNs propagate information directly over typed edges. R-GCN~\cite{schlichtkrull2018modeling} applies relation-specific transformations, and RGAT~\cite{busbridge2019relational} uses relation-dependent attention. HetGNN~\cite{zhang2019heterogeneous} combines heterogeneous neighborhoods with node content, HGT~\cite{hu2020heterogeneous} parameterizes attention by node and edge types, and SimpleHGN~\cite{lv2021we} augments a graph-attention backbone~\cite{velickovic2017graph} with edge-type embeddings. PHGT~\cite{lu2024heterogeneous} develops a heterogeneous graph Transformer based on poly-tokenization. ie-HGCN~\cite{yang2021interpretable} hierarchically aggregates objects and types, while SlotGAT~\cite{zhou2023slotgat} preserves type-specific feature slots to reduce semantic mixing. These models enrich relation- or node-dependent aggregation, but their structural aggregation is generally not conditioned separately on each target label.

\paragraph{Multi-label graph methods.}
Multi-label graph learning mainly models node-label compatibility and dependencies among labels. Gao et al.~\cite{gao2019semi} embed nodes and labels in a shared space, LANC~\cite{zhou2021multi} incorporates label-aware compatibility into neighborhood representations, and LARN~\cite{xiao2022semantic} combines label-aware representation learning with semantic label correlations. CorGCN~\cite{bei2025correlation} constructs label-correlated graph views, while LIP~\cite{sunmulti} propagates label influences through graph representations. Related label-side models include KGGR~\cite{chen2020knowledge}, which organizes label relations using external knowledge, and LSAN~\cite{xiao2019label}, which learns label-specific document representations. In heterogeneous networks, Zhou and Liu~\cite{zhou2014activity} combine collaboration and activity graphs, Dos Santos et al.~\cite{dos2016multilabel} learn transductive Gaussian embeddings for type-specific label spaces, and TriPer~\cite{gupta2025persona} addresses scarce-label persona identification on dynamic user-product graphs. These methods adapt graph learning or representation learning to multi-label targets, but do not explicitly select typed semantic channels for each node-label pair.

At an architectural level, LASA is also related to conditional sparse routing. Sparsely gated mixture-of-experts models~\cite{shazeer2017outrageously} and Switch Transformers~\cite{fedus2022switch} route an input or token to a subset of experts, while Graph Mixture of Experts~\cite{wang2023graph} allows nodes to select among aggregation experts. LASA instead routes each node-label pair over schema-grounded semantic channels and complements the resulting anchor with a label-independent full-graph representation. Thus, prior work provides heterogeneous aggregation, semantic-structure discovery, label-dependency modeling, and conditional routing, whereas LASA focuses on node-label-conditioned normalized allocation over a finite semantic channel set.

\section{Additional Sensitivity Analysis}\label{app:sensitivity}


\subsection{Sensitivity to Label Regularization Weight}

We investigate the effect of the label regularization weight $\lambda_{\mathrm{label}}$ by varying it over $\{0.01,0.05,0.1,0.15,0.2\}$, with $\lambda_{\mathrm{label}}=0$ serving as the unregularized baseline. Each setting is evaluated over five runs using the same data split and random seeds, and the final value is selected based on mean validation performance.
\begin{table}[t]
    \centering
    \begin{tabular}{lccc}
        \toprule
        $\lambda_{\mathrm{label}}$
        & Micro-F1 & Macro-F1 & Sample-F1 \\
        \midrule
        0    & 0.6318 & 0.6061 & 0.6241 \\
        0.01 & 0.6481 & 0.6230 & 0.6304 \\
        0.05 & 0.6659 & 0.6474 & 0.6512 \\
        0.10 & \textbf{0.6669} & \textbf{0.6514}
             & \textbf{0.6591} \\
        0.15 & 0.6535 & 0.6412 & 0.6373 \\
        0.20 & 0.6472 & 0.6251 & 0.6294 \\
        \bottomrule
    \end{tabular}
    \caption{Sensitivity to the label regularization
    weight $\lambda_{\mathrm{label}}$.
    Results are averaged over five runs.}
    \label{tab:lambda_sensitivity}
\end{table}
As shown in Table~\ref{tab:lambda_sensitivity}, moderate regularization improves performance across all three F1 metrics, with the best results achieved at $\lambda_{\mathrm{label}}=0.1$.
Further increasing the weight reduces performance, suggesting that excessive regularization may constrain
task-specific representation learning.

\subsection{Sensitivity to Maximum Meta-path Length} \label{app:length_sensitivity}
We vary the maximum meta-path length $L_{\max}$ while fixing $B_{\max}=8$. As shown in Table~\ref{tab:length_sensitivity}, performance on IMDB dataset improves as $L_{\max}$ increases from 2 to 4 and then saturates, suggesting that longer meta-paths provide limited additional benefits.
\begin{table}[t]
    \centering
    \begin{tabular}{cc}
        \toprule
        $L_{\max}$ & Micro-F1 \\
        \midrule
        2 & 0.33 \\
        3 & 0.36 \\
        4 & \textbf{0.45} \\
        5 & \textbf{0.45} \\
        \bottomrule
    \end{tabular}
    \caption{Sensitivity to the maximum meta-path 
    length $L_{\max}$ with $B_{\max}=8$.}
    \label{tab:length_sensitivity}
\end{table}

\end{document}